\documentclass[]{interact}

\usepackage[T1]{fontenc}
\usepackage[utf8]{inputenc}
\usepackage{textcomp}
\usepackage{array,longtable,pdflscape}
\usepackage{xurl}
\usepackage[hidelinks]{hyperref}

\usepackage{natbib}
\bibpunct[, ]{(}{)}{,}{a}{}{,}

\makeatletter
\def\LT@makecaption#1#2#3{%
  \LT@mcol\LT@cols c{\hbox to\z@{\hss\parbox[t]\LTcapwidth{%
    \tabledim\z@\tablecaptionfont{\tablenumfont #2}\hskip7pt\ignorespaces #3\par\vskip4pt}\hss}}}
\makeatother

\begin{document}

\articletype{REVIEW ARTICLE}

\title{Reinforcement Learning for Spatial Decision Making: Methodological Gaps in GIScience and a Research Agenda}

\author{
\name{Ebenezer Afrifa-Yamoah\textsuperscript{a}\thanks{CONTACT Ebenezer Afrifa-Yamoah (Lead, Spatial Machine Learning Working Group). Email: e.afrifayamoah@ecu.edu.au}, Stephen Bradshaw\textsuperscript{b}, Yaw Kwaafo Awuah-Mensah\textsuperscript{a}, Bright Wiredu Nuakoh\textsuperscript{c}, Wei Hong Tan\textsuperscript{d}, Wallelgn Melese Tema\textsuperscript{e}, Francky Fouedjio\textsuperscript{a,d,f} and Emet Arya\textsuperscript{a,d}}
\affil{\textsuperscript{a}Mathematical Applications \& Data Analytics Research Group, School of Science, Edith Cowan University, Perth, Australia; \textsuperscript{b}Department of Primary Industries and Regional Development, Perth, Australia; \textsuperscript{c}African Institute for Mathematical Sciences (AIMS), 17 KN 16 Ave, Kigali, Rwanda; \textsuperscript{d}Data \& Analytics, Rio Tinto, 152-158 St Georges Terrace, Perth, WA 6000, Australia; \textsuperscript{e}Pan African University Institute for Water and Energy (PAUWES), Tlemcen, Algeria; \textsuperscript{f}Kaplan Business School Pty Ltd, Perth Campus, 1325 Hay St, West Perth, WA, 6005, Australia}
}

\maketitle

\begin{abstract}
Reinforcement learning (RL) is increasingly used for spatial decision-making, including navigation, coordination, sensor placement, and resource allocation, but evaluation practices remain underdeveloped. This scoping review synthesises spatial RL research across computer science, robotics, ecology, conservation, water management, forestry, transportation, and GIScience within a common Markov decision process framework. We identify six methodological gaps: spatial state representation, reward specification, evaluation under geographic distribution shift, safety-aware deployment, cross-geography generalisation, and simulation-to-reality transfer. Four small, reproducible simulations (30 independent seeds each) illustrate these gaps; they are didactic and do not rank methods. In one, with the learning algorithm fixed, adding the other agent's position to the state increased two-agent success in a one-lane corridor from 0\% to 97\%; in another, policies that solved all training configurations of a moving-obstacle task failed partly or completely on held-out rows, depending on state representation. To address the gaps, we propose encoder benchmarks, reward-ablation reporting, a six-step held-out geography protocol, a practitioner flowchart, and a three-level safety maturity framework.
\end{abstract}

\begin{keywords}
reinforcement learning; spatial decision support; Markov decision process; methodological review; research agenda; geospatial analytics; GIScience
\end{keywords}

\section{Introduction}\label{sec:1}

Spatial decision making involves selecting actions whose consequences depend on location, terrain, proximity, or spatial context \citep{fouedjio2024,afrifayamoah2026}. It underpins applications such as robot navigation, autonomous driving, precision agriculture, environmental monitoring, facility siting, emergency response, and urban planning. Traditionally, spatial decision support has relied on optimisation and heuristic search methods, including integer programming, cellular automata, and metaheuristics \citep{church2009,longley2015}. While effective for static, well-defined problems, these approaches are less suited to sequential decisions in non-stationary environments with complex reward structures. Reinforcement learning (RL) offers a natural framework for such adaptive spatial decision making \citep{sutton2018}.

RL has advanced rapidly through deep function approximation, with breakthroughs in Atari \citep{mnih2015}, Go \citep{silver2016}, and legged locomotion \citep{hwangbo2019}. These successes involve spatial reasoning and have inspired applications in GIScience adjacent domains including conservation \citep{lapeyrolerie2022}, adaptive environmental management \citep{chapman2023}, wildfire modelling \citep{subramanian2018}, and spatial resource allocation \citep{zhang2024}. The literature is nonetheless fragmented. Robotics emphasises embodiment, operations research focuses on combinatorial structure, and GIScience prioritises geographic realism. These communities share few benchmarks, evaluation standards, or citation networks. Existing RL reviews \citep{arulkumaran2017,kiran2022} focus on algorithmic classifications rather than the challenges of geographic deployment.

This paper synthesises spatial RL research and identifies six interlocking methodological challenges: (1) spatial state representation, (2) reward specification, (3) evaluation under geographic distribution shift, (4) safety-aware deployment, (5) generalisation across regions and embodiments, and (6) simulation to reality transfer. Gaps 1 and 3 are spatially specific; Gaps 2, 4, 5, and 6 are general RL concerns that spatial settings aggravate. We do not claim that closing these gaps requires less algorithmic progress; we argue that they are prerequisites for spatial RL to become reliable rather than promising. Methods that cannot generalise across geographies, operate within safety constraints, or scale to realistic data are unlikely to gain operational trust.

\subsection{Relation to existing reviews}\label{sec:1.1}

We position our contribution against the closest reviews explicitly. \citet{arulkumaran2017} surveyed deep RL algorithms at a general level; we adopt their taxonomy and add spatially specific augmentations (Section~\ref{sec:3}). \citet{kiran2022} reviewed RL for autonomous driving, restricted to on-road settings; our synthesis extends to environmental monitoring, wildfire management, and adaptive sensing. \citet{zhang2021} and \citet{nguyen2020} surveyed multi-agent RL at the algorithmic level; our Problem B and Section~\ref{sec:5.5} frame multi-agent RL as a subclass of spatial coordination. \citet{zhu2023} reviewed transfer learning in RL; our Gap 5 reformulates their discussion around geographic distribution shift. \citet{kirk2023} surveyed generalisation in deep RL; our held-out geography protocol (Section~\ref{sec:6.1.1}) proposes a spatially specific implementation of their evaluation ideas.

In the applied literature, \citet{lapeyrolerie2022} reviewed deep RL for conservation and \citet{chapman2023} bridged adaptive management with RL. The closest work to ours in spirit is \citet{zhang2024}, which surveys RL applications in spatial resource allocation from a GIScience perspective. Our contribution differs in four ways: we unify their application domains under a single sequential decision framework; we name six methodological gaps that cross domain boundaries and argue that they interlock; we add four small reproducible problems built as controlled contrasts rather than relying on narrative synthesis alone; and we translate the analysis into a research agenda with explicit horizons and a practitioner checklist. Our synthesis complements theirs rather than replacing it.

\section{Review Methodology}\label{sec:2}

This is a scoping and methodological review rather than a systematic effectiveness review. Its sampling strategy is designed for coverage of methods and application areas rather than exhaustive enumeration. We structure the reporting around PRISMA-ScR guidance for scoping reviews \citep{tricco2018} and describe here the choices a reader needs to judge how representative our corpus is.

\subsection{Databases, time window, and search clusters}\label{sec:2.1}

We searched five databases: Web of Science Core Collection, Scopus, IEEE Xplore, ACM Digital Library, and Google Scholar (used as a coverage supplement for grey literature and recent preprints). The time window ran from January 1990 to March 2026, with emphasis on 2015 to 2026, when deep RL became dominant and applied literatures in ecology, GIScience, and remote sensing most rapidly incorporated RL. Foundational algorithmic references published before 2015 were retained regardless of date. Eighteen thematic clusters structured the search across three axes: algorithm families (A1 to A5), spatial application domains (D1 to D10), and cross-cutting methodological concerns (M1 to M3). Cluster D1 (robot navigation) illustrates the pattern: [robot* OR autonomous vehicle* OR mobile robot*] AND [reinforcement learning OR deep RL OR policy gradient OR Q learning] AND [navigation OR path planning OR obstacle avoidance]. Boolean queries for all eighteen clusters are in Supplementary Appendix A (Supplementary Table S1).

\subsection{Inclusion, exclusion, and screening}\label{sec:2.2}

Inclusion required a record to be in English and to be a peer-reviewed article or book chapter, or a preprint (arXiv, bioRxiv, or SocArXiv) posted between January 2023 and March 2026 that had been cited in an indexed source or superseded by a peer-reviewed publication by June 2026. A record also had to meet at least one content test: an algorithmic contribution relevant to spatial decision making, a spatial case study using RL, or a methodological synthesis relevant to GIScience. Exclusion eliminated non-spatial applications with no transferable content, generic deep learning surveys without RL coverage, workshop abstracts without full text, and duplicate publications. Screening proceeded in two stages, title and abstract and then full text. Approximate flow: about 3,400 records identified before deduplication, about 1,900 after deduplication, about 250 read in full, and 98 retained. The final reference list contains 112 works because foundational and methodological references cited for context were added during writing.

\subsection{Classification and its limitations}\label{sec:2.3}

Every work in the final reference list was classified into one of twelve applied domains (robot navigation and manipulation; autonomous vehicles; UAV, swarm and robot teams; sensor placement and adaptive sensing; environmental monitoring; conservation and wildlife; forestry and wildfire; water and reservoirs; urban and facility planning; transportation; remote sensing; GIS and RL integration) or into a foundational and methodological category. Each reference was assigned to the domain of its primary substantive application; the coding sheet in the repository lists every assignment. The reference corpus was classified by the corresponding author, with borderline records adjudicated by a coauthor. The corpus was not independently double coded, and we did not compute inter-rater agreement (Supplementary Appendix C).

\section{A Unifying Framework for Spatial Reinforcement Learning}\label{sec:3}

Disparate spatial RL problems share a common mathematical skeleton. Recognising it is the first step in organising a fragmented literature, and it provides the vocabulary in which the methodological gaps of Section~\ref{sec:5} can be stated precisely.

\begin{figure}
\centering
\includegraphics[width=1\linewidth]{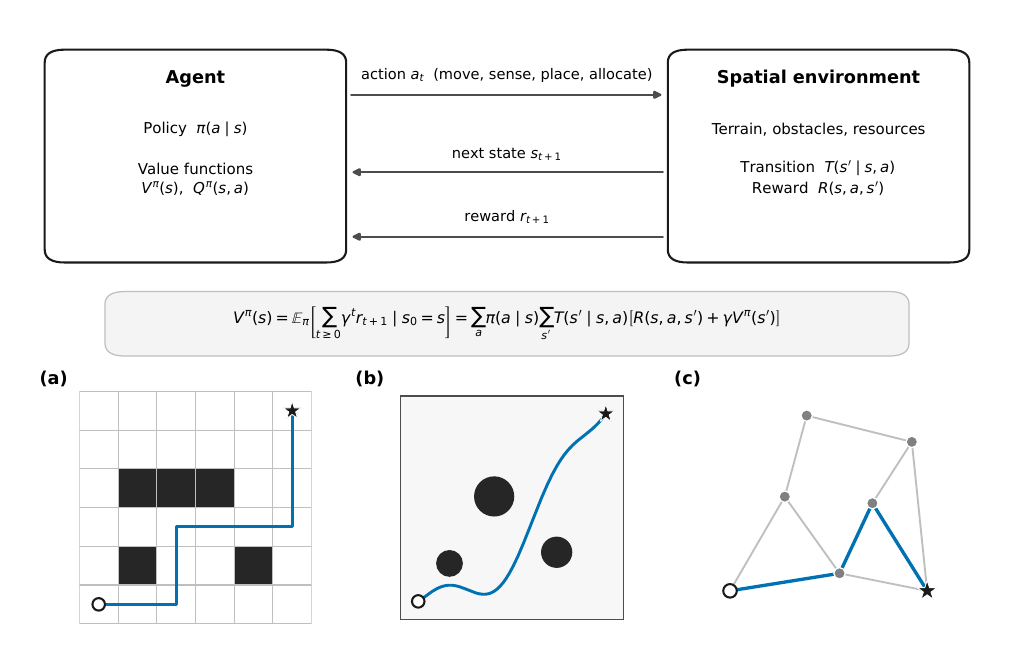}
\caption{The spatial MDP. An agent acts on a spatial environment and receives the next state and a reward; its policy is learned to maximise expected discounted return, defined by the value function and its Bellman expectation equation (centre). Lower panels show three state representations used across spatial applications: (a) discrete grid, (b) continuous space with a trajectory, and (c) graph or network. Open circles mark starts, stars goals, black shapes obstacles, and dark blue a learned path.}\label{fig:1}
\end{figure}

A Markov decision process (MDP) is a tuple (\textit{S}, \textit{A}, \textit{T}, \textit{R}, \textit{\ensuremath{\gamma}}). In spatial settings the state space \textit{S} represents the agent's configuration together with relevant environmental features: a pose on a grid, a continuous (\textit{x}, \textit{y}) position, a belief over a sensed field, or a joint descriptor for several agents. The action space \textit{A} encodes available choices: move in a compass direction, apply a continuous control input, place a sensor, allocate a treatment. The transition function \textit{T}(\textit{s\ensuremath{'}} | \textit{s}, \textit{a}) encodes environmental dynamics, including stochasticity. The reward \textit{R}(\textit{s}, \textit{a}, \textit{s\ensuremath{'}}) encodes the spatial objective, such as arrival at a goal, avoidance of collision, coverage of demand, or information gain about an uncertain field. The discount factor \textit{\ensuremath{\gamma}} \ensuremath{\in} [0, 1) trades immediate against delayed reward; in long-horizon spatial problems it is typically close to one. An agent learns a policy \textit{\ensuremath{\pi}}: \textit{S} \ensuremath{\rightarrow} \ensuremath{\Delta}(\textit{A}) that maximises expected cumulative discounted reward, with the value functions \textit{V}\textsuperscript{\ensuremath{\pi}}(\textit{s}) and \textit{Q}\textsuperscript{\ensuremath{\pi}}(\textit{s}, \textit{a}) and the Bellman equations relating them. Figure~\ref{fig:1} presents these objects alongside three canonical spatial state representations: discrete grid, continuous space, and graph.

The single-agent MDP is a starting point rather than an endpoint. Many spatial applications require its immediate generalisations. Multi-agent problems are stochastic games or decentralised POMDPs rather than single-agent MDPs \citep{littman1994,bernstein2002}. Active sensing and adaptive experimental design are belief-state POMDPs whose optimal policies are intractable in general \citep{kaelbling1998}. Problems with hard safety constraints are constrained MDPs \citep{altman1999}. Problems whose horizon is undefined or hierarchical require the options framework \citep{sutton1999}. Throughout this manuscript we describe navigation, coordination, sensing, and allocation as sharing a common sequential decision vocabulary while differing across several modelling components: state space, action space, transition dynamics, reward, observation model, constraints, horizon, and agent structure. The unifying lens makes cross-domain method transfer visible; its limitation is that the tuple abstraction hides modelling choices that turn out to be decisive in practice.

\subsection{The algorithmic landscape}\label{sec:3.1}

\begin{figure}
\centering
\includegraphics[width=1\linewidth]{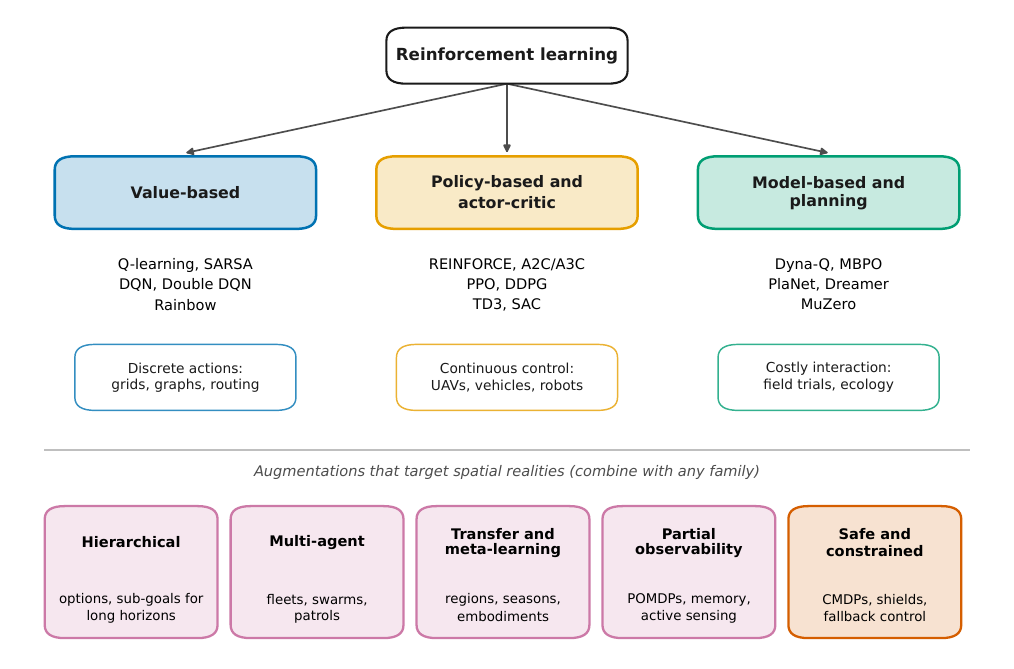}
\caption{Algorithmic taxonomy. Three base families (value-based, policy-based and actor-critic, model-based and planning) are augmented by mechanisms that address characteristic spatial challenges: long horizons (hierarchical RL), multiple decision makers (multi-agent RL), transfer across regions (transfer and meta-learning), incomplete state (POMDPs and memory), and deployment safety (constrained and shielded RL). The taxonomy is a navigational aid, not a classification; most contemporary systems combine elements from several branches. Colours carry the same meaning in every figure: dark blue value-based, orange policy-based, green model-based, purple augmentations, vermilion hazards and safety.}\label{fig:2}
\end{figure}

RL algorithms fall into three families. Value-based methods estimate \textit{Q}(\textit{s}, \textit{a}) directly and derive policies greedily; Q-learning \citep{watkins1992} and State-Action-Reward-State-Action \citep[SARSA;][]{rummery1994} are the tabular canon, with the Deep Q-Network \citep[DQN;][]{mnih2015} and its successors extending them to high-dimensional inputs. Policy-based and actor-critic methods parameterise \textit{\ensuremath{\pi}} directly and improve it by gradient ascent on expected return; Proximal Policy Optimization \citep[PPO;][]{schulman2017}, Deep Deterministic Policy Gradient \citep[DDPG;][]{lillicrap2016}, Twin Delayed DDPG \citep[TD3;][]{fujimoto2018}, and Soft Actor-Critic \citep[SAC;][]{haarnoja2018} dominate continuous control. Model-based methods learn an explicit environment model and plan within it, as in Dyna \citep{sutton1991}, Dreamer \citep{hafner2020}, MuZero \citep{schrittwieser2020}, and Model-Based Policy Optimization \citep[MBPO;][]{janner2019}. They are attractive when environmental interaction is expensive, which has encouraged their adoption in ecology and conservation, where field experiments are costly and slow \citep{lapeyrolerie2022,chapman2023}. Figure~\ref{fig:2} and Table~\ref{tab:1} organise these families alongside the five augmentations that target specific spatial realities: hierarchical decomposition, multi-agent coordination, transfer and meta-learning, partial observability, and safety-constrained learning.

\begin{landscape}

\begingroup
\footnotesize
\setlength{\LTcapwidth}{\linewidth}
\setlength{\LTpre}{6pt}\setlength{\LTpost}{6pt}
\begin{longtable}{>{\raggedright\arraybackslash\hspace{0pt}}p{\dimexpr 0.1396\linewidth-2\tabcolsep-0.2pt\relax}>{\raggedright\arraybackslash\hspace{0pt}}p{\dimexpr 0.1620\linewidth-2\tabcolsep-0.2pt\relax}>{\raggedright\arraybackslash\hspace{0pt}}p{\dimexpr 0.1620\linewidth-2\tabcolsep-0.2pt\relax}>{\raggedright\arraybackslash\hspace{0pt}}p{\dimexpr 0.1844\linewidth-2\tabcolsep-0.2pt\relax}>{\raggedright\arraybackslash\hspace{0pt}}p{\dimexpr 0.1732\linewidth-2\tabcolsep-0.2pt\relax}>{\raggedright\arraybackslash\hspace{0pt}}p{\dimexpr 0.1788\linewidth-2\tabcolsep-0.2pt\relax}}
\caption{Algorithm families for spatial RL: canonical choices, best-suited spatial problems, key strengths and weaknesses, and primary references.}\label{tab:1}\\
\toprule
\textbf{Family} & \textbf{Canonical algorithms} & \textbf{Best suited for} & \textbf{Strengths} & \textbf{Limitations} & \textbf{Primary references} \\
\midrule
\endfirsthead
\multicolumn{6}{l}{\textit{(continued)}}\\
\toprule
\textbf{Family} & \textbf{Canonical algorithms} & \textbf{Best suited for} & \textbf{Strengths} & \textbf{Limitations} & \textbf{Primary references} \\
\midrule
\endhead
\bottomrule
\endfoot
Value-based & Q-learning, SARSA, DQN, Double DQN, Rainbow & Discrete action spaces (grids, graphs, discrete routing) & Sample-efficient in small discrete spaces; interpretable Q-tables; well-understood convergence & Struggles with continuous actions; brittle under function approximation (deadly triad) & \citet{watkins1992}; \citet{rummery1994}; \citet{mnih2015} \\ \addlinespace[2pt]
Policy-based / actor-critic & REINFORCE, A2C/A3C, PPO, DDPG, TD3, SAC & Continuous control (UAVs, driving, manipulation) & Handles continuous actions natively; stable with PPO-style trust regions; maximum-entropy variants explore well & Sample-hungry; sensitive to hyperparameters; on-policy methods waste data & \citet{williams1992}; \citet{schulman2017}; \citet{lillicrap2016}; \citet{haarnoja2018} \\ \addlinespace[2pt]
Model-based / planning-augmented & Dyna-Q, MuZero, MBPO, PlaNet, Dreamer & Sample-limited spatial tasks (agriculture, env. sampling) & Amortises data via model; planning horizon can be long; model supports off-policy evaluation & Model error compounds over horizon; harder to implement; requires model-fit diagnostics & \citet{sutton1991}; \citet{schrittwieser2020}; \citet{hafner2020}; \citet{janner2019}; \citet{lapeyrolerie2022} \\ \addlinespace[2pt]
Hierarchical (augmentation) & Options, FeUdal Networks, HIRO & Long-horizon problems with reusable sub-tasks & Decomposes credit assignment; enables transferable sub-policies & Sub-goal discovery is fragile; termination conditions often hand-coded & \citet{sutton1999}; \citet{vezhnevets2017} \\ \addlinespace[2pt]
Multi-agent (augmentation) & Independent Q, MADDPG, COMA, QMIX & Fleets, swarms, competitive games & Captures coordination without explicit communication; CTDE scales to tens of agents & Non-stationarity; credit assignment across agents; scales poorly beyond \textasciitilde{}50 agents & \citet{lowe2017}; \citet{foerster2018}; \citet{rashid2020}; \citet{yang2014}; \citet{xu2021} \\ \addlinespace[2pt]
Transfer / meta (augmentation) & Domain randomisation, MAML, RL\textsuperscript{2} & Deployment across regions, seasons, embodiments & Amortises learning across tasks; few-shot adaptation on new geographies & Meta-objective is subtle to specify; randomisation sacrifices single-domain performance & \citet{tobin2017}; \citet{finn2017}; \citet{taylor2009}; \citet{subramanian2018} \\ \addlinespace[2pt]
Safe / constrained (augmentation) & CMDPs, Lagrangian PPO, shielding & Safety-critical deployment (AVs, sprayers, drones, ecological flow) & Bounds tail risk; composable with any base algorithm; supports liability regimes & Conservative policies lose reward; constraint estimation is itself hard & \citet{altman1999}; \citet{ray2019}; \citet{alshiekh2018} \\
\end{longtable}
\endgroup

\end{landscape}

\subsection{Why the unification matters}\label{sec:3.2}

The MDP unification is a methodological lens more than an algorithmic result (Table~\ref{tab:2}). It has three immediate consequences. It exposes that choices presented in the literature as algorithmic, such as DQN versus PPO, are often downstream of earlier and less visible choices about state and reward; two papers using different algorithms on superficially similar problems may be comparing state encodings more than policy architectures. It lets apparently unrelated applications share results: adaptive sensing and multi-agent coordination both involve reward sparsity and partial observability, and advances in one translate to the other once the MDP is stated precisely. And it clarifies what a methodological gap is. A gap is not a missing algorithm but a missing discipline around a specific element of the MDP (reward design, state representation, evaluation protocol, safety wrapper) whose absence compromises all downstream algorithmic choices.

We also flag a broader framing. RL is one method family among several for spatial sequential decision problems, not always the appropriate one. Dynamic programming, stochastic programming, approximate dynamic programming, model predictive control, robust optimisation, and mixed integer programming with rolling horizon reformulations directly address many sequential settings and are often preferable when a well specified environment model is available or when constraints are hard and safety-critical. RL's amortised policy learning is advantageous primarily when environmental interaction can be scaled, when the environment model is unknown or too complex to specify analytically, or when adaptation to observed change must proceed faster than replanning permits. We return to this framing in Section~\ref{sec:7}.

\subsection{The six methodological gaps named}\label{sec:3.3}

The gaps we address in Section~\ref{sec:5} are, in brief:

\begin{itemize}

\item Gap 1 (Spatial state representation): The field lacks consensus on how to encode heterogeneous geographic data (rasters, vectors, graphs, point clouds) into inputs that preserve spatial inductive biases without inflating sample complexity.

\item Gap 2 (Reward specification): Sparse goal-only rewards fail on large maps; ad hoc shaping distorts optimal policies. Principled reward engineering is underdeveloped relative to its operational importance.

\item Gap 3 (Evaluation under distribution shift): Spatial policies are routinely trained and evaluated on the same geography, with little protocol for out-of-distribution testing across regions, seasons, or perturbations.

\item Gap 4 (Safety-aware deployment): Few spatial RL systems carry the safety instrumentation (constraint satisfaction, shielding, fallback rules) required for operational use, and even fewer are evaluated against safety-explicit baselines.

\item Gap 5 (Generalisation across geographies and embodiments): A policy that works in one warehouse, city, or field rarely transfers without extensive retraining. The field lacks both the benchmarks and the algorithmic commitments needed to make generalisation the default.

\item Gap 6 (Sim-to-real transfer): The pipeline from simulator-trained policy to deployed system is ad hoc. Domain randomisation, dynamics randomisation, and real-to-sim refinement exist but are rarely integrated into reproducible deployment workflows.

\end{itemize}

Each of these is visible in the literature; none has been treated as a coordinated research agenda. Sections~\ref{sec:5} and~\ref{sec:6} argue that they must be.

\begin{landscape}

\begingroup
\scriptsize
\setlength{\LTcapwidth}{\linewidth}
\setlength{\LTpre}{6pt}\setlength{\LTpost}{6pt}
\begin{longtable}{>{\raggedright\arraybackslash\hspace{0pt}}p{\dimexpr 0.1206\linewidth-2\tabcolsep-0.2pt\relax}>{\raggedright\arraybackslash\hspace{0pt}}p{\dimexpr 0.1357\linewidth-2\tabcolsep-0.2pt\relax}>{\raggedright\arraybackslash\hspace{0pt}}p{\dimexpr 0.1106\linewidth-2\tabcolsep-0.2pt\relax}>{\raggedright\arraybackslash\hspace{0pt}}p{\dimexpr 0.1307\linewidth-2\tabcolsep-0.2pt\relax}>{\raggedright\arraybackslash\hspace{0pt}}p{\dimexpr 0.1156\linewidth-2\tabcolsep-0.2pt\relax}>{\raggedright\arraybackslash\hspace{0pt}}p{\dimexpr 0.1156\linewidth-2\tabcolsep-0.2pt\relax}>{\raggedright\arraybackslash\hspace{0pt}}p{\dimexpr 0.1256\linewidth-2\tabcolsep-0.2pt\relax}>{\raggedright\arraybackslash\hspace{0pt}}p{\dimexpr 0.1456\linewidth-2\tabcolsep-0.2pt\relax}}
\caption{Spatial MDP taxonomy mapping problem archetypes to typical state representations, action spaces, reward structures, constraint types, evaluation metrics, and open challenges.}\label{tab:2}\\
\toprule
\textbf{Problem archetype} & \textbf{Typical state representation} & \textbf{Typical action space} & \textbf{Typical reward structure} & \textbf{Typical constraint types} & \textbf{Common evaluation metrics} & \textbf{Unresolved challenges} & \textbf{Anchor references} \\
\midrule
\endfirsthead
\multicolumn{8}{l}{\textit{(continued)}}\\
\toprule
\textbf{Problem archetype} & \textbf{Typical state representation} & \textbf{Typical action space} & \textbf{Typical reward structure} & \textbf{Typical constraint types} & \textbf{Common evaluation metrics} & \textbf{Unresolved challenges} & \textbf{Anchor references} \\
\midrule
\endhead
\bottomrule
\endfoot
Grid navigation & Discrete cell coordinates; local neighbourhood window & Discrete (compass moves) & Sparse goal reward plus step cost or shaped reward & Wall and obstacle collision penalties & Steps to goal; success rate; return curve & Scaling to large rasters; representation of heterogeneous terrain & \citet{watkins1992}; \citet{mnih2015} \\ \addlinespace[2pt]
Network routing & Node identifier; graph embedding; edge features & Discrete (next node choice) & Negative edge cost cumulated to destination & Capacity constraints; time windows & Route cost; travel time; solution quality vs. optimal & Dynamic edge weights; multi commodity routing & \citet{dai2017}; \citet{kool2019} \\ \addlinespace[2pt]
UAV and drone control & Continuous position and velocity; visual pixel input; LiDAR & Continuous (thrust vectors) & Task completion reward with control cost & Airspace constraints; battery; no fly zones & Success rate; energy consumed; time to task & Sim-to-real; wind and weather robustness & \citet{hwangbo2019}; \citet{kendall2019} \\ \addlinespace[2pt]
Adaptive sensing & Posterior belief over field (mean and variance) & Discrete cell choice or continuous position & Information gain; utility weighted by posterior mean & Sensor counts budget; energy cost & Reconstruction RMSE; cover metric; entropy reduction & Non-stationary fields; multi sensor coordination & \citet{krause2008}; \citet{flaspohler2019} \\ \addlinespace[2pt]
Multi-agent coordination & Joint or per agent local observation; communication signal & Joint discrete or continuous & Individual reward plus interaction penalty or shared reward & Collision penalties; fairness constraints & Joint return; conflict count; equity metrics & Non stationarity; scaling beyond 50 agents; credit assignment & \citet{lowe2017}; \citet{rashid2020} \\ \addlinespace[2pt]
Sequential resource allocation & Current resource stocks; demand forecast; spatial demand map & Discrete (which zone to allocate to) or continuous (amount) & Weighted sum of demand served, efficiency, equity & Total budget; per zone limits; equity constraints & Coverage; equity index; return; regret & Fairness auditing; stakeholder preference elicitation & \citet{yang2014}; \citet{xu2021}; \citet{zhang2024} \\ \addlinespace[2pt]
Dynamic obstacle avoidance & Agent pose plus obstacle state (position and velocity) & Discrete or continuous & Goal reward plus collision penalty plus time penalty & Safety envelope; distance to obstacle & Success rate; collision rate; time to goal & Multi obstacle scaling; stochastic obstacle dynamics & \citet{rummery1994}; \citet{kendall2019}; \citet{richter2019} \\ \addlinespace[2pt]
Land use planning & Zoned raster with feature layers (population, ecology, transport) & Discrete (allocate zone class) over sequential parcels & Multi-objective (economic, ecological, equity) & Zoning rules; contiguity; ecological corridors & Multi-objective Pareto surface; stakeholder rank & Preference contestation; long-horizon reward & \citet{church2009}; \citet{longley2015}; \citet{zhang2024} \\ \addlinespace[2pt]
Landscape fire management & Landscape raster (fuel load, moisture, wind); fire spread state & Discrete (thin, burn, firebreak, no action) per cell or region & Loss avoidance minus intervention cost; ecological co benefits & Budget for interventions; ecological no-go zones & Damage avoided; intervention efficiency; ecological metric & Fire dynamics fidelity; climate non stationarity & \citet{subramanian2018}; \citet{altamimi2022}; \citet{murray2025} \\ \addlinespace[2pt]
Water and reservoir operations & Reservoir levels; inflow forecast; downstream demand & Continuous (release volumes) or discrete (release class) & Weighted sum of hydropower, ecological flow, supply reliability & Reservoir capacity; ecological flow minimums; ramping limits & Reliability; resilience; ecological deficit & Multi-objective preference elicitation; climate non stationarity & \citet{phankamolsil2025}; \citet{wu2024}; \citet{ficchi2016} \\
\end{longtable}
\endgroup

\end{landscape}

\section{Illustrations from four canonical problems}\label{sec:4}

Arguments about methodological gaps carry weight only when they engage concrete behaviour. We examine four small, reproducible simulations: single-agent navigation (Problem A), two agents crossing a one-lane corridor (Problem B), adaptive sensor placement on a Gaussian process field (Problem C), and crossing a patrolling obstacle (Problem D). Each problem is small enough to audit and is built as a contrast: one element of the decision problem (state, reward, training distribution, or learning algorithm) varies while the others stay fixed. Every condition was trained with 30 independent seeds and evaluated greedily, with exploration switched off, and every number, table, and figure in this section is generated from one results file by the archived code (Open Research). Full specifications (summarised in Supplementary Table S2), statistical conventions, and complete results are in Supplementary Appendix B. The problems are didactic rather than benchmark grade: their purpose is to make the gaps of Section~\ref{sec:5} concrete, not to rank methods. Table~\ref{tab:3} summarises the contrasts.

\subsection{Problem A: reward and state representation in grid navigation}\label{sec:4.1}

\begin{figure}
\centering
\includegraphics[width=1\linewidth]{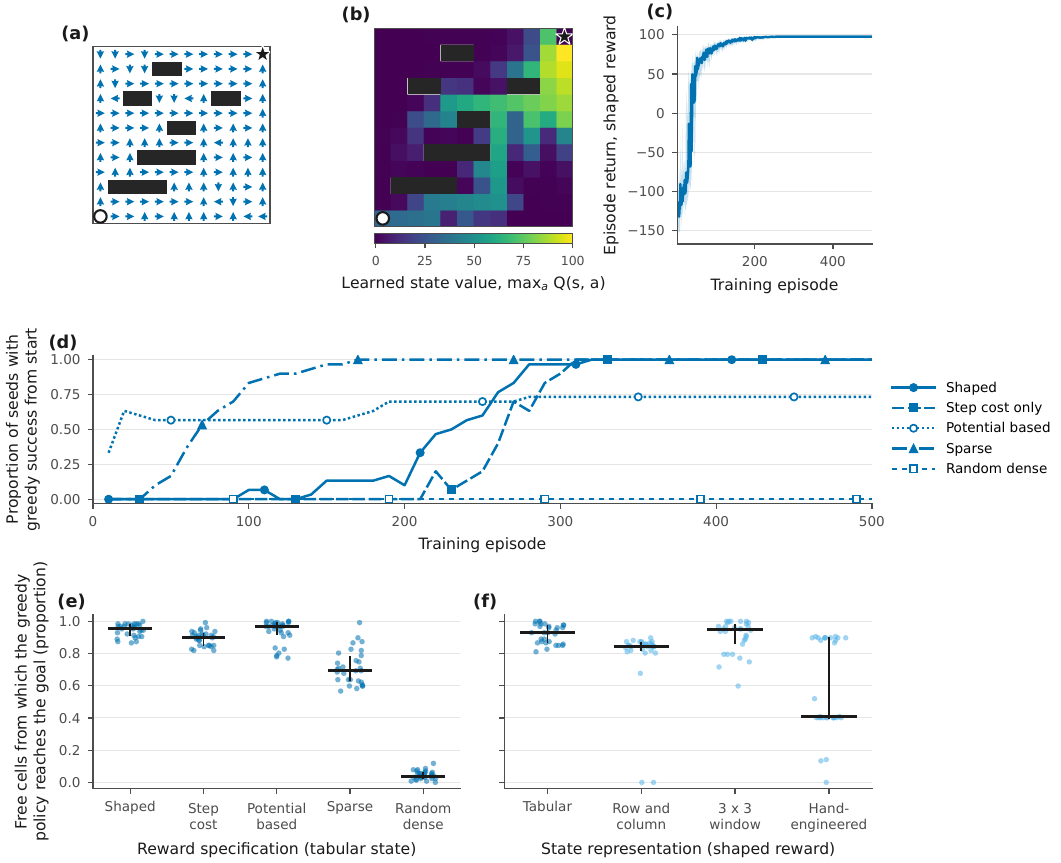}
\caption{Problem A, Q-learning in a 12 \ensuremath{\times} 12 gridworld (30 seeds per condition). (a) Map with start (open circle), goal (star), obstacles (black), and the greedy policy of seed 0 under the shaped reward. (b) Learned state values of the same run. (c) Episode return under the shaped reward; line is the median and band the interquartile range across seeds. (d) Proportion of seeds whose greedy policy reaches the goal from the start, checked every 10 episodes, for five rewards. (e) Proportion of free cells from which the final greedy policy reaches the goal, by reward. (f) The same measure for four state representations under the shaped reward, with the learning rate tuned separately for each; light blue marks compressed states. In (e) and (f) dots are seeds, bars medians, and vertical lines interquartile ranges.}\label{fig:3}
\end{figure}

A Q-learning agent navigated a 12 \ensuremath{\times} 12 gridworld from a fixed start to a single goal around 16 obstacle cells (Figure~\ref{fig:3}a). All conditions shared the exploration schedule (\textit{\ensuremath{\varepsilon}}-greedy decaying from 1.0 to 0.05), discount 0.95, a budget of 500 episodes of at most 200 steps, and random tie-breaking between equal action values. Policies were evaluated greedily from the start and from every free cell; the second measure, the proportion of free cells from which the greedy policy reaches the goal, records how much of the map the policy has learned. With the algorithm and the tabular state fixed, we compared five rewards that all pay +100 at the goal: sparse (nothing else), step cost only (\textminus{}0.1 per step), the shaped default (step cost plus \textminus{}5 for bumping an obstacle and \textminus{}1 for a wall), potential-based shaping with negative Manhattan distance as potential \citep{ng1999}, and a dense but uninformative reward that adds a fixed, zero-mean random value to each cell.

By the end of training the greedy policy reached the goal from the start in all 30 seeds for every reward except two: potential-based shaping (22 of 30) and the random dense reward (0 of 30; Figure~\ref{fig:3}d). Coverage of the map separated the rewards more sharply (Figure~\ref{fig:3}e): the median proportion of free cells from which the greedy policy reached the goal was 0.97 for potential-based shaping, 0.96 for the shaped default, 0.90 for step cost only, 0.70 for the sparse reward, and 0.04 for the random dense reward (Supplementary Table S3). Among the rewards whose greedy policy succeeded from the start in every seed, the sparse reward got there first (median first greedy success at episode 70, against 185 for the shaped reward) but left much of the map unlearned. A plausible mechanism is that action values initialised at zero are optimistic relative to negative step costs, which drives the shaped agents to explore systematically. Two cautions follow. With ties between equal action values broken by action index rather than at random, a common default, the sparse result depended on an arbitrary ordering: the greedy policy reached the goal from the start in 30 of 30 seeds when the first action pointed towards the goal and in 0 of 30 when it pointed away (Supplementary Table S4). Potential-based shaping preserves the optimal policy in theory \citep{ng1999}, yet only 23 seeds ever reached greedy success from the start, possibly because with \textit{\ensuremath{\gamma}} < 1 its shaping term rewards staying in place far from the goal; those that did reached it earliest (median episode 20).

With the shaped reward fixed, we compared the tabular state with three linear function approximations: row and column indicators, a 3 \ensuremath{\times} 3 occupancy window around the agent plus the goal offset, and eight hand-engineered features. Each learning rate was tuned on 20 separate seeds. All four representations found the goal within a median of 5 to 8 episodes, yet the greedy policy reached the goal from the start in 30 of 30 seeds for the tabular state, 22 for the window, 18 for row and column indicators, and 13 for the hand-engineered features, and median coverage ranged from 0.95 (window) and 0.93 (tabular) to 0.41 (hand-engineered, where coverage was bimodal: 13 seeds covered more than 0.8 of the map and 14 between 0.3 and 0.6; Figure~\ref{fig:3}f; Supplementary Table S5). How quickly an agent first finds the goal says little about the policy it ends with; with algorithm and reward fixed, the representation decided the latter.

\subsection{Problem B: what each agent observes}\label{sec:4.2}

\begin{figure}
\centering
\includegraphics[width=1\linewidth]{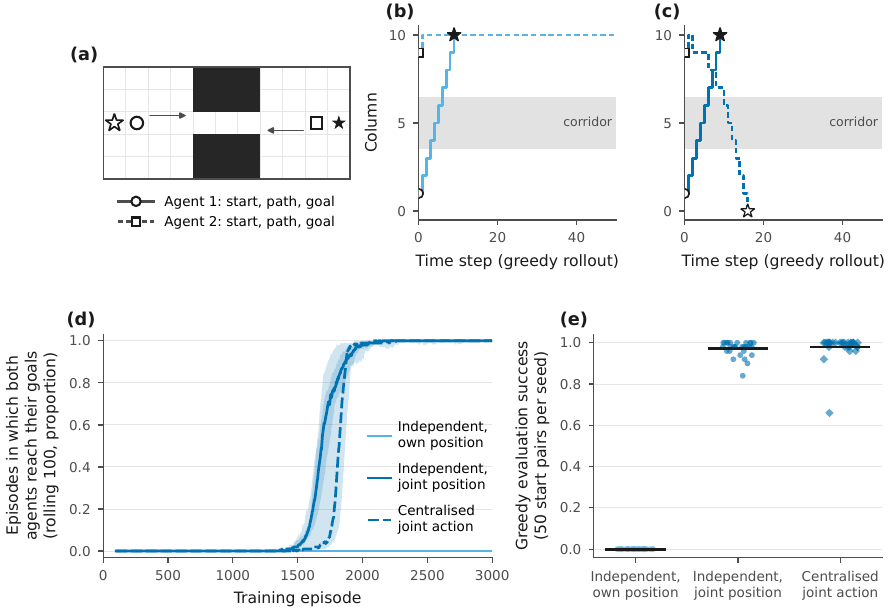}
\caption{Problem B, two agents crossing a one-lane corridor (30 seeds per learner). (a) Map with walls (black) and the start and goal of agent 1 (circle, filled star) and agent 2 (square, open star). (b, c) Column position over time in a greedy rollout from the starts in (a) for independent learners that observe their own position (b) or both positions (c); solid line agent 1, dashed line agent 2, grey band the corridor, star arrival at a goal. (d) Proportion of training episodes in which both agents reached their goals (rolling window of 100 episodes; median and interquartile range across seeds). (e) Greedy evaluation success over 50 random start pairs per seed; dots are seeds and bars means. Light blue marks the learner with a restricted state.}\label{fig:4}
\end{figure}

Two agents had to swap sides of a 5 \ensuremath{\times} 11 grid whose rooms connect only through a three-cell, one-lane corridor, so their shortest paths meet head on and one agent must yield (Figure~\ref{fig:4}a). Each agent received +100 on reaching its goal and \textminus{}0.1 per step, and both received \textminus{}10 for a collision (entering the same cell or swapping cells). Start positions were drawn at random within each room. Three tabular learners had the same rewards, a budget of 3,000 episodes, and the same exploration schedule: independent Q-learners that observe only their own position, independent Q-learners that observe both positions, and a centralised learner over both positions and the 25 joint actions. Each independent learner learned from its own reward and the centralised learner from their sum. The first contrast varies the state with the algorithm fixed; the second varies the learning architecture, and with it the learning signal, with the state fixed.

Independent learners that observed only their own position never completed the swap in greedy evaluation: success was 0 of 50 start pairs in every seed. In Figure~\ref{fig:4}b one agent reaches its goal while the other retreats to the far edge of its own room and stays there, behaviour consistent with an agent that cannot observe when the corridor is free and so cannot learn when crossing is safe. Adding the other agent's position to each learner's state raised mean success to 0.97 [0.96, 0.98], with one agent stepping aside (Figure~\ref{fig:4}c). With that joint state fixed, replacing the independent learners by a centralised joint-action learner changed mean success to 0.98 [0.95, 1.00] (Cliff's \ensuremath{\delta} = 0.34, Holm-adjusted \textit{p} = 0.013). The centralised learner achieved perfect evaluation in more seeds (20 against 10) but took longer to complete the swap (median 22 against 17 steps; Supplementary Table S6). Here the state specification decided whether coordination was possible at all, while the learning architecture refined it.

Tabular learners on a small map are far from fleets of tens of agents \citep{wang2022a}. Centralised training with decentralised execution, as in MADDPG \citep{lowe2017} and QMIX \citep{rashid2020}, addresses that scale and is not tested here. Multi-agent RL for spatial coordination at urban scale, including traffic signal control \citep{chu2020,wang2022b,hu2024}, ride hailing \citep{xu2023}, and green security games for wildlife protection \citep{yang2014,fang2015,xu2021}, is discussed in Section~\ref{sec:5.5}.

\subsection{Problem C: learned and heuristic policies for sensor placement}\label{sec:4.3}

Problem C asks where to place 20 sensors, one at a time, on a 30 \ensuremath{\times} 30 pollution field so that a Gaussian process (GP) reconstruction of the whole field is as accurate as possible, a problem studied for fixed and robotic monitoring networks \citep{krause2008,singh2009,hsieh2015}. Fields are sums of three Gaussian plumes with random centres, widths, and amplitudes, observed with noise. We treat it as a belief-state MDP: the state is the observation history (equivalently, the GP posterior under fixed hyperparameters), the action is an unsensed cell, the horizon is 20, and performance is the root mean square error (RMSE) of the posterior mean over all 900 cells after the last placement, together with recall of the top decile of hotspot cells. Two learning algorithms, REINFORCE \citep[a linear softmax policy gradient;][]{williams1992} and linear Q-learning, score each unsensed cell from the same four standardised features: posterior mean, posterior standard deviation, distance to the nearest sensor, and distance to the grid edge. Each was trained with two rewards: the reduction in RMSE at each step, which sums to the evaluation objective, and the measured concentration at the chosen cell, a plausible hotspot-seeking objective. Each of the four combinations was trained 30 times on 1,500 generated fields and evaluated on 30 held-out test fields shared with six heuristic rules: random, posterior mean greedy (\textit{\ensuremath{\kappa}} = 0), upper confidence bound \citep[UCB, \textit{\ensuremath{\kappa}} = 1.5;][]{srinivas2010}, maximum posterior variance, integrated variance reduction \citep[IVR;][]{mackay1992,cohn1996}, and farthest-point space filling. Because the posterior variance of a GP with fixed hyperparameters does not depend on the observed values, maximum variance, IVR, and space filling each produce one fixed design; only greedy, UCB, and the learned policies adapt to what they observe.

\begin{figure}
\centering
\includegraphics[width=1\linewidth]{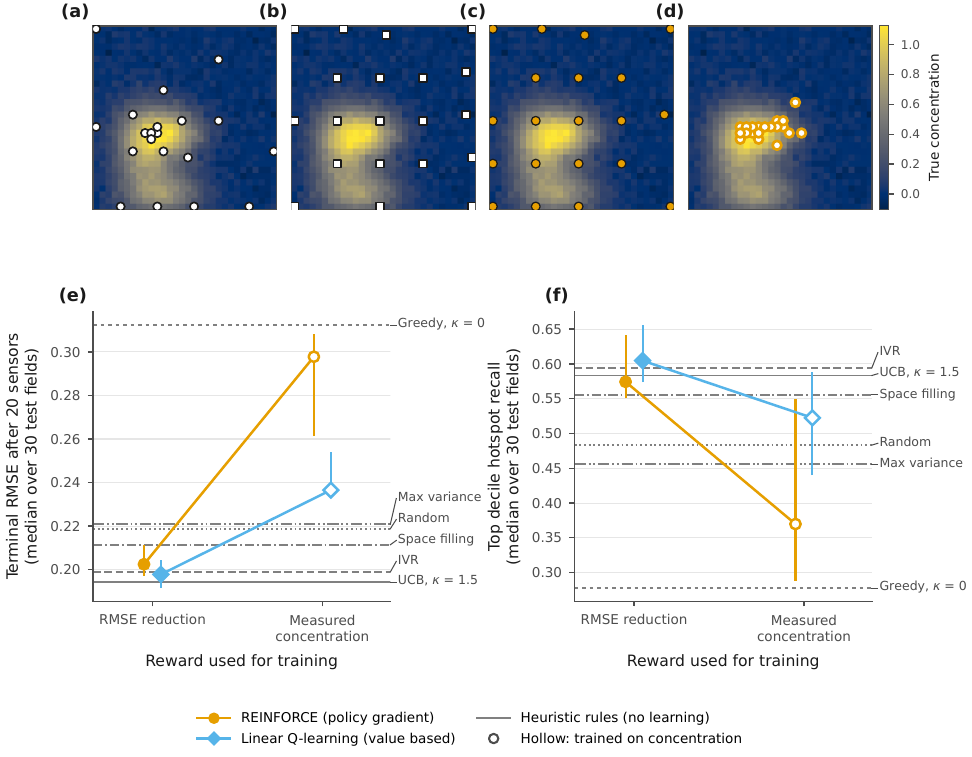}
\caption{Problem C, sensor placement on a Gaussian process field (30 held-out test fields; each learned policy trained 30 times). (a to d) Placements of 20 sensors on test field 0 (background: true concentration) by UCB with \textit{\ensuremath{\kappa}} = 1.5, space filling, REINFORCE trained on RMSE reduction, and REINFORCE trained on measured concentration (learned policies from training run 0 of 30). (e) Terminal RMSE and (f) top-decile hotspot recall of the four learned combinations by training reward (filled markers RMSE reduction, open markers concentration) and algorithm (orange REINFORCE; light blue linear Q-learning, whose four features compress the state). Points are medians over test fields of the run-averaged score, vertical lines 95\% bootstrap intervals, and grey horizontal lines the medians of the six heuristic rules.}\label{fig:5}
\end{figure}

With the RMSE reward the median RMSE was 0.202 for REINFORCE and 0.198 for Q-learning, a small difference that the signed-rank test detected (Holm-adjusted \textit{p} = 0.040) although the bootstrap interval of the median paired difference, Q-learning minus REINFORCE, included zero (\textminus{}0.007 [\textminus{}0.014, 0.003]; Supplementary Tables S7 and S8). Changing the reward with the algorithm fixed had a larger effect: training on measured concentration raised RMSE by a median paired difference of 0.089 [0.050, 0.109] for REINFORCE and 0.048 [0.028, 0.061] for Q-learning and lowered hotspot recall (Figure~\ref{fig:5}e, f; Supplementary Table S8). The concentration-trained REINFORCE policy did what its reward asked and clustered sensors on the largest plume (Figure~\ref{fig:5}d), whereas the RMSE-trained policy spread them in a near-regular lattice (Figure~\ref{fig:5}c). With the concentration reward the algorithm also mattered: Q-learning's RMSE was lower than REINFORCE's by a median paired difference of 0.051, consistent with the smaller relative weight it placed on the posterior mean (Supplementary Table S10). On the standard test fields neither RMSE-trained policy was detectably better than UCB, IVR, or space filling (differences within \ensuremath{\pm}0.02 RMSE, not significant after Holm adjustment) or than random placement (Supplementary Table S11), and greedy placement was worst (0.312). On shifted fields with five narrower plumes, eight of the ten methods ended with a higher RMSE than the prior mean with no sensors (0.227) on most fields, consistent with a GP length scale too long for the narrower plumes. IVR improved on the prior in 19 of 30 fields, and the RMSE-trained policies had lower RMSE than UCB (Holm-adjusted \textit{p} = 0.032 and 0.041) but improved on the prior in only 12 and 15 fields (Supplementary Tables S7 and S11; Supplementary Figure S2). On the standard fields UCB had its lowest median RMSE at \textit{\ensuremath{\kappa}} = 2 rather than the default 1.5 (Supplementary Table S9 and Figure S1).

Problem C illustrates Gap 2 directly. With state and learning machinery identical, a plausible reward that was not aligned with the evaluation objective changed what the policy did and degraded the metric that mattered, by more than the difference between two quite different learning algorithms when the reward was aligned. It also shows why classical baselines and a no-action reference belong in every spatial RL comparison: the learned policies were not detectably better than well-designed rules, a fixed space-filling design that ignores the data was not detectably worse at this budget, and under the distribution shift most methods did not improve on placing no sensors, which only the no-action reference reveals. These are findings for one small problem with fixed GP hyperparameters; with hyperparameters learned from data, non-stationary fields, or longer budgets, adaptivity may matter more.

\subsection{Problem D: a moving obstacle and held-out geography}\label{sec:4.4}

\begin{figure}
\centering
\includegraphics[width=1\linewidth]{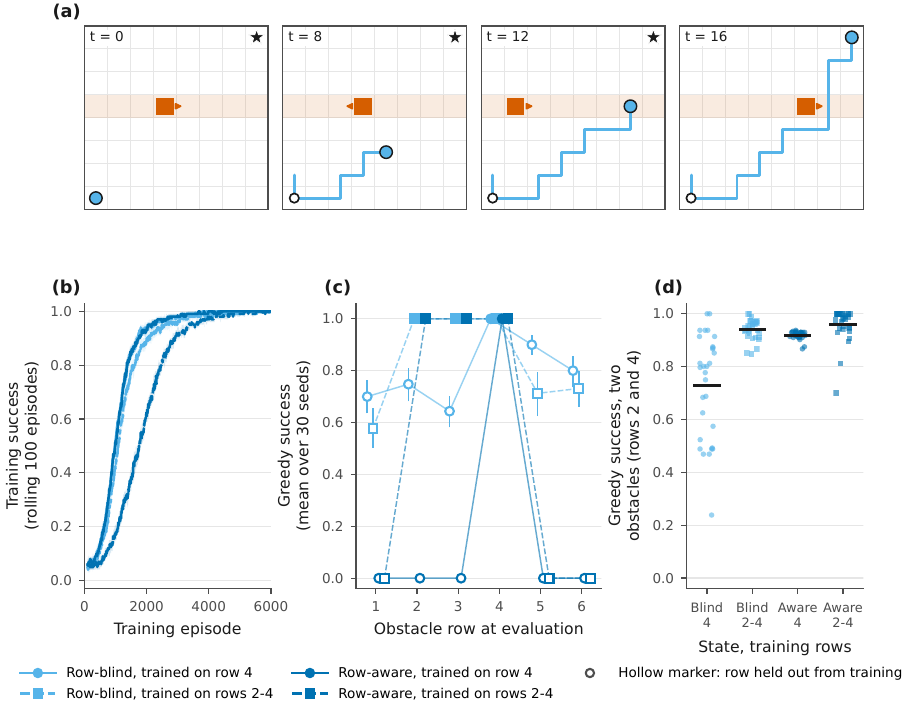}
\caption{Problem D, crossing a patrolling obstacle (SARSA, 30 seeds per condition). (a) Greedy rollout of a row-blind policy trained on row 4 (seed 0): the agent times its approach so that it enters the obstacle's row (shaded) when the obstacle (vermilion) is far away, and crosses. (b) Training success (rolling window of 100 episodes; median and interquartile range). (c) Greedy success for each obstacle row at evaluation, averaged over seeds with 95\% bootstrap intervals; filled markers are rows seen in training and open markers held-out rows. (d) Greedy success with obstacles on rows 2 and 4 at once; dots are seeds and bars means. Light blue marks the row-blind state and dark blue the row-aware state; solid lines and circles training on row 4, dashed lines and squares training on rows 2 to 4.}\label{fig:6}
\end{figure}

A SARSA agent crossed an 8 \ensuremath{\times} 8 grid from the bottom-left to the top-right corner while one obstacle patrolled a row, bouncing between the edges (Figure~\ref{fig:6}a). A collision, including swapping cells with the obstacle, ended the episode as a failure (\textminus{}20); the goal paid +100 and each step cost \textminus{}0.5. We crossed two state representations with two training distributions. The row-blind state holds the agent's position and the obstacle's column and direction (1,024 states); the row-aware state adds the obstacle row (8,192 states). Training placed the obstacle either always on row 4 or on a row drawn from rows 2 to 4 in each episode (6,000 episodes, 30 seeds). Greedy evaluation enumerated all 16 initial obstacle positions and directions for every obstacle row from 1 to 6, so training and held-out rows were scored exactly, and a compositional test placed obstacles on rows 2 and 4 at once.

All four conditions reached 100\% greedy success on every training row (Figure~\ref{fig:6}c), so in-distribution evaluation could not tell them apart. Held-out rows could. The row-aware policies failed every rollout on every unseen row: each unseen row maps to states never visited in training, for which a tabular policy has no learned action. The row-blind policies, unable to tell rows apart, retained mean success of 0.80 [0.77, 0.83] when trained on row 4 and 0.67 [0.64, 0.71] when trained on rows 2 to 4, measured on rows 1, 5, and 6. Widening the training distribution lowered this held-out success (Cliff's \ensuremath{\delta} = \textminus{}0.68, Holm-adjusted \textit{p} < 0.001) but raised success with two simultaneous obstacles (from 0.73 to 0.94; Figure~\ref{fig:6}d; Supplementary Table S12). The row-aware policies also often succeeded with two obstacles (0.92 and 0.96), but Supplementary Appendix B.5 traces this to the default action in states never visited in training, so it does not indicate transfer. Observing more of the environment did not by itself produce transfer to unseen rows. The same timing problem arises in autonomous driving \citep{sallab2017,kendall2019} and in landscape fire management, where the moving hazard is the fire front \citep{subramanian2018,altamimi2022,murray2025}.

Problem D exposes Gap 3, because only held-out rows revealed the differences between policies, and Gap 5, because neither tabular representation transferred fully to unseen rows and the row-aware one did not transfer at all; function approximation that shares structure across rows, or domain randomisation over the full deployment distribution, would be needed. Section~\ref{sec:6.1.1} uses this problem to illustrate the held-out geography protocol.

\subsection{What the illustrations show}\label{sec:4.5}

Table~\ref{tab:3} summarises the four problems. They are small didactic simulations, not multi-task benchmarks, and the patterns below hold in these settings; they agree qualitatively with wider evidence on seed variance and generalisation in RL \citep{agarwal2021,kirk2023,levine2020} but do not establish general rankings.

Where the state or the reward changed with the algorithm fixed, the effects were often large: map coverage in Problem A ranged from 0.70 to 0.97 across four plausible rewards (0.04 under the uninformative one), and greedy success from the start ranged from 13 to 30 of 30 seeds across representations; joint success in Problem B rose from 0.00 to 0.97 when the other agent's position entered the state; held-out success in Problem D was 0 for row-aware and 0.67 to 0.80 for row-blind policies; and terminal RMSE in Problem C rose by a median paired difference of 0.048 to 0.089 under a misaligned reward. The algorithm was varied in two problems. In Problem C the two algorithms differed by 0.007 RMSE (median paired difference) with the aligned reward, a small but detectable difference, and by 0.051 with the misaligned one. In Problem B the centralised learner, which also learned from the summed reward, changed success by about one percentage point, again detectably (Cliff's \ensuremath{\delta} = 0.34, Holm-adjusted \textit{p} = 0.013). In Problems A, B, and D, a specification choice decided whether a policy worked at all. With only two algorithm contrasts, these simulations cannot compare the influence of algorithm and specification. Whether these patterns hold generally would require preregistered factorial benchmarks that vary state representation, reward, algorithm family, tuning budget, and environment distribution independently (Section~\ref{sec:6}).

Evaluation choices also changed conclusions. A success-from-start check gave three of the five rewards in Problem A the same score (30 of 30 seeds) while map coverage separated them; in-distribution evaluation rated all four policies in Problem D as perfect while held-out rows separated them sharply; and an undocumented tie-breaking rule decided whether the sparse reward in Problem A appeared to work. Each would have been invisible in a single seed, single metric, same-map report, which is why the reporting standards of Section~\ref{sec:6} ask for multiple seeds, multiple metrics, and held-out geography.

Sample complexity also scales poorly. The row-aware learner in Problem D needed a median of 3,003.5 episodes to reach 95\% training success over three obstacle rows on an 8 \ensuremath{\times} 8 grid and did not transfer to other rows at all. Real spatial problems have state spaces many orders of magnitude larger, so progress depends on problem specification and representation as much as on faster optimisation, as Section~\ref{sec:5} develops.

These illustrations have limits. The four problems are small and synthetic and use tabular or linear learners; most hyperparameters were set once rather than tuned per condition; and the analyses are exploratory and were not preregistered. Non-significant tests are not evidence of equivalence, and no result is claimed to transfer to real spatial decision problems. Supplementary Appendix C.2 gives the full limitations, including those of the review itself.

\begingroup
\footnotesize
\setlength{\LTcapwidth}{\linewidth}
\setlength{\LTpre}{6pt}\setlength{\LTpost}{6pt}
\begin{longtable}{>{\raggedright\arraybackslash\hspace{0pt}}p{\dimexpr 0.1481\linewidth-2\tabcolsep-0.2pt\relax}>{\raggedright\arraybackslash\hspace{0pt}}p{\dimexpr 0.2222\linewidth-2\tabcolsep-0.2pt\relax}>{\raggedright\arraybackslash\hspace{0pt}}p{\dimexpr 0.2222\linewidth-2\tabcolsep-0.2pt\relax}>{\raggedright\arraybackslash\hspace{0pt}}p{\dimexpr 0.2963\linewidth-2\tabcolsep-0.2pt\relax}>{\raggedright\arraybackslash\hspace{0pt}}p{\dimexpr 0.1112\linewidth-2\tabcolsep-0.2pt\relax}}
\caption{The four canonical problems: design, contrast, main result (30 seeds per condition), and the gaps each illustrates.}\label{tab:3}\\
\toprule
\textbf{Problem} & \textbf{Design} & \textbf{Contrast} & \textbf{Main result} & \textbf{Gaps illustrated} \\
\midrule
\endfirsthead
\multicolumn{5}{l}{\textit{(continued)}}\\
\toprule
\textbf{Problem} & \textbf{Design} & \textbf{Contrast} & \textbf{Main result} & \textbf{Gaps illustrated} \\
\midrule
\endhead
\bottomrule
\endfoot
A, grid navigation (Fig.~\ref{fig:3}) & 12 \ensuremath{\times} 12 grid, 4 moves; Q-learning; +100 at goal & Algorithm fixed; five rewards (A1) or four state representations (A2) & Map coverage 0.70 to 0.97 across four plausible rewards, 0.04 for random dense; greedy success from start 13 to 30 of 30 seeds across representations; sparse result depends on tie-breaking & Gap 1; Gap 2 \\ \addlinespace[2pt]
B, two agents in a corridor (Fig.~\ref{fig:4}) & 5 \ensuremath{\times} 11 grid, one-lane corridor, 5 moves each; +100 goal, \textminus{}10 collision, \textminus{}0.1 step & State varied (own vs joint position), then architecture varied (independent vs centralised) & Success 0.00 \ensuremath{\rightarrow} 0.97 with joint state; 0.97 \ensuremath{\rightarrow} 0.98 with centralised learner & Gap 1 \\ \addlinespace[2pt]
C, sensor placement (Fig.~\ref{fig:5}) & 30 \ensuremath{\times} 30 GP field, 20 placements; REINFORCE and linear Q-learning on posterior features; six heuristics & 2 \ensuremath{\times} 2: reward (RMSE reduction vs concentration) \ensuremath{\times} algorithm; held-out and shifted test fields & Reward raised RMSE by 0.048 to 0.089 (median paired differences); algorithm 0.007 (aligned reward, Holm p = 0.040) or 0.051 (misaligned); standard fields: learned policies not detectably better than UCB, IVR, space filling, or random; shifted fields: most methods did not improve on the no-sensor prior & Gap 2; Gap 3 \\ \addlinespace[2pt]
D, moving obstacle (Fig.~\ref{fig:6}) & 8 \ensuremath{\times} 8 grid, patrolling obstacle; SARSA; collisions terminal & State (row-blind vs row-aware) \ensuremath{\times} training rows (4 vs 2 to 4); evaluated on rows 1 to 6 & 100\% on training rows for all; held-out rows 1, 5, 6: 0 (row-aware) vs 0.67 to 0.80 (row-blind) & Gap 3; Gap 5 \\
\end{longtable}
\endgroup

\section{Six Methodological Gaps}\label{sec:5}

The six gaps introduced in Section~\ref{sec:3.3} and illustrated by the problems of Section~\ref{sec:4} share a common structure. Each concerns an aspect of the MDP, or of its deployment, that is routinely treated as a background engineering choice rather than a first-order research question. Each therefore receives less scrutiny than the algorithmic choice it conditions, and each has accumulated practices that would not survive systematic evaluation.

\subsection{Gap 1: Spatial state representation}\label{sec:5.1}

Spatial data come in many forms: regular rasters, vector geometries, graph networks, point clouds, multi-scale hierarchies. The field lacks consensus on how to encode these inputs for RL without inflating sample complexity or discarding inductive biases. Raster encoders inherit convolutional architectures from computer vision \citep{mnih2015}, but realistic geographies contain sharp discontinuities, topological constraints, and scale-dependent features that convolutions handle poorly. Graph neural networks \citep{battaglia2018,sanchezgonzalez2020} expose adjacency directly but commit to a fixed graph topology. Hybrid and attention-based encoders \citep{vaswani2017,wang2022b} are more flexible but computationally heavier and less well understood theoretically. Published results therefore often cannot be compared because their state encodings differ, and generalisation across geographic settings is compromised from the encoder onward. Problems A, B, and D show how much the encoding alone can change a policy; a systematic study of spatial state representation, with standardised benchmarks that test encoders rather than policies, remains absent.

The gap is most acute for GIScience applications because geographic data routinely mix modalities. A precision-agriculture agent must reason simultaneously about a raster of multispectral imagery, a vector boundary of field parcels, a graph of irrigation connections, and a point cloud of elevation data. Current practice forces practitioners to commit to one modality and lose the others, or to hand-engineer fusion layers that are rarely comparable across papers \citep{zhang2024}. RL has been combined with GIS for flood susceptibility mapping \citep{yousefi2026}, disease spread prediction in aquaculture \citep{karras2023}, spatial indexing \citep{gu2023}, alignment of historical maps \citep{duan2020}, and image classification and poverty mapping from remote sensing \citep{liu2024,ayush2021}, but these efforts remain scattered across domains rather than building toward a shared encoder benchmark. Progress here requires benchmark suites that expose where representations succeed and fail, and an evaluation culture that treats the encoder as a first-order object of study rather than an implementation detail.

\subsection{Gap 2: Reward specification}\label{sec:5.2}

Reward design determines what the agent learns, and in spatial problems it is harder than commonly acknowledged. A sparse goal-only reward is uninformative in large maps and can produce long, purposeless exploration. Shaped rewards accelerate learning but risk distorting the optimal policy unless the shaping is potential-based \citep{ng1999}. Multi-objective rewards (fuel, safety, comfort, time, ecological footprint) require weightings that encode value judgements practitioners are often reluctant to make explicit \citep{hadfieldmenell2017,roijers2013}, and these weightings change over time and differ between stakeholders. In Problem A the reward, with the algorithm fixed, decided how much of the map the policy could navigate (0.70 to 0.97 of free cells across four plausible rewards, 0.04 under an uninformative one), and in Problem C one learning algorithm trained on two plausible rewards produced policies of very different quality on the evaluation metric. Papers nonetheless routinely present reward functions as minor implementation details, without justification or sensitivity analysis.

Two sub-problems deserve attention. The first is latent preference: in land-use planning or environmental management the objective is itself contested, and different stakeholders would specify different rewards. Multi-objective formulations of reservoir operation \citep{wu2024} make trade-offs auditable, but they remain rare; most spatial RL systems commit to a single reward and so pass a value judgement around the deliberative processes that would normally scrutinise it \citep{chapman2022}. The second is temporal credit: rewards that accrue over long horizons (seasonal yield, long-term ecological health) give learning signals too weak to drive learning without shaping, and shaping at these horizons is poorly understood. Conservation science has begun to engage these questions through partially observable MDPs and interpretable adaptive management formulations \citep{ferrermestres2021,lapeyrolerie2022}, but the lessons have not propagated to the wider spatial RL community. A culture of reward ablation, reporting how much of a gain the reward rather than the algorithm explains, is needed before comparative claims can be trusted, and it must extend to sensitivity analysis over the value judgements embedded in reward weights.

\subsection{Gap 3: Evaluation under geographic distribution shift}\label{sec:5.3}

Gap 3 is a measurement gap: a deficiency in evaluation protocols and reporting standards that prevents the field from measuring how well policies generalise. A policy trained and evaluated on the same map reports training performance, not deployment performance. Rigorous evaluation requires geographic held-out sets (maps, regions, or seasons not seen during training) and reporting of the gap between in-distribution and out-of-distribution performance. Autonomous driving does this through datasets such as nuScenes and Waymo Open \citep{kiran2022}, but it is rare in UAV coordination, sensor placement, precision agriculture, and urban routing. Problem D shows the cost: four policies that were indistinguishable on their training rows differed from complete failure to majority success on held-out rows.

The absence of distribution-shift evaluation produces an optimistic literature: methods appear robust because they are never tested off their home terrain. The problem compounds when the shift is structured rather than random. A policy trained on peri-urban maps may fail in dense urban cores, one trained in a temperate season may collapse in monsoon conditions, one trained on one orebody may not transfer to another, and one trained on one watershed's hydrology may break under a different inflow regime \citep{phankamolsil2025}. Ecology has confronted analogous structured shifts as regime changes and tipping points, where a policy trained under one regime cannot be assumed to work under another \citep{lapeyrolerie2022,chapman2023}. Each shift requires deliberate construction, and no single held-out split captures them all. A minimum standard would require every spatial RL paper to report at least one out-of-distribution evaluation, with the geographic split documented and defensible; a stronger standard, which GIScience is well placed to lead, would report several types of shift: geographic, temporal, climatic, and distributional. Section~\ref{sec:6.1.1} develops a protocol.

\subsection{Gap 4: Safety-aware deployment}\label{sec:5.4}

Deployment of a spatial RL policy creates physical consequences: vehicles move, sprayers release chemicals, sensors consume battery, drones enter airspace. Safety is non-negotiable for operational use, yet the safety infrastructure attached to published policies is minimal. To organise the discussion of what closing the gap requires, we propose a three-level maturity taxonomy that current literature routinely conflates, drawing on surveys of safe RL and of the challenges of real-world RL \citep{garcia2015,dulacarnold2021}. We stress that this is a proposed taxonomy for organising the discussion, not an empirically validated maturity model; the balance across levels will differ by application domain.

Level (i) is the conceptual safety framework: the mathematical structure that specifies the constraint \citep[a constrained MDP;][]{altman1999}, the shielding logic \citep{alshiekh2018}, or the risk sensitive objective \citep{ray2019}. At this level a paper proposes a method that in principle constrains policy behaviour. Level (ii) is simulation-based safety evaluation: the empirical demonstration inside a simulator that the constraint holds with high probability, ideally under stress test scenarios that expose the tails of the constraint distribution. Level (iii) is real-world deployment certification: the regulatory, liability, and monitoring apparatus that governs an operational system in the field, which typically includes a certified safety envelope, a monitored deployment plan with defined intervention thresholds, a rollback procedure to a legacy controller if the learned policy is shown to violate its envelope, a post incident audit protocol, and, for high consequence deployments, an independent review of the reward and constraint specification against stakeholder preferences.

Most published spatial RL work operates at level (i), some includes level (ii) evaluation, and level (iii) is the exception. This is not a failure of individual papers; level (iii) requires domain institutions, legal frameworks, and operational monitoring infrastructure that academic groups typically lack. The correct inference is that adding a shielded outer layer to a learned policy is a necessary condition for a serious deployment case, not a sufficient one. The distinction matters because a level (i) contribution is often presented as if it were a level (iii) deployment claim, which distorts the field's assessment of what has been achieved. Operationalising the taxonomy would require measurable entry and exit criteria at each level (tractable constraint estimators at level (i); constraint violation probabilities with confidence intervals and human intervention rates at level (ii); specific regulatory apparatus at level (iii)), which we do not develop here and which depend on collaboration with regulators and operators.

The gap is widened by an evaluation asymmetry that persists even at level (ii). Reward curves are easy to plot and visually compelling; safety violation curves are harder to construct because violations are rare by construction, and their distribution is heavy tailed. The consequence is that safety is often reported qualitatively while performance is reported quantitatively, and the two end up in different sections of the paper rather than the same table. Closing this evaluation asymmetry requires both algorithmic work \citep[better constraint estimators, more compositional shields;][]{shalevshwartz2016} and the less glamorous work of publishing reference safety architectures, safety benchmarks with realistic tail event distributions, and reporting conventions that treat safety as first-order evidence rather than a qualifying footnote. For GIScience deployments in particular, the domain institutions that would host level (iii) certification (land agencies, water authorities, transport regulators) have exactly the operational expertise the RL community lacks. Bridging the two communities so that levels (i), (ii), and (iii) can be developed in dialogue is one of the highest-impact medium-horizon deliverables in the research agenda of Section~\ref{sec:6}.

\subsection{Gap 5: Generalisation across geographies and embodiments}\label{sec:5.5}

Gap 5 is a capability gap: a deficiency in learned models that prevents policies from generalising even when the evaluation protocol is clear. Problem D illustrated the shallow form of this gap: row-aware tabular policies that succeeded on every training configuration failed completely once the obstacle moved to an unseen row, and row-blind ones kept only part of their success. Generalisation across geographies is more demanding still. A warehouse policy does not transfer to a new warehouse, an agricultural policy does not transfer across regions, and an environmental monitoring policy does not transfer across seasons. Transfer learning \citep{taylor2009,zhu2023}, meta-learning \citep{finn2017,duan2016}, and diffusion policies for offline generalisation \citep{ada2024} offer algorithmic responses, but their spatial applications remain sparse.

Domain randomisation \citep{tobin2017} is the pragmatic alternative: train on a broad distribution of simulated environments and accept reduced performance on any single one in exchange for robustness across all. For GIScience applications, where heterogeneity of geography is the rule, randomisation at training or meta-learning at adaptation is likely to become a default, although in Problem D a wider training distribution did not improve transfer to unseen rows for either tabular representation. The deeper obstacle is conceptual: generalisation requires a theory of what the relevant geographic distribution is. Is an agricultural policy meant to generalise across soil types, climatic zones, management regimes, or all three? Each commitment implies a different training distribution and evaluation protocol, and the literature rarely makes it explicit. Gap 5 differs from Gap 3 in remedy: Gap 3 requires evaluation protocols, whereas Gap 5 requires algorithmic and architectural advances (better transfer, meta-learning, domain randomisation, foundation models). A single benchmark can address both, but measurement and capability advance on different timescales and require different investments.

\subsection{Gap 6: Sim-to-real transfer}\label{sec:5.6}

Simulation is how spatial RL methods are developed; reality is where they must be deployed. The pipeline connecting the two is ad hoc. Domain randomisation and dynamics randomisation \citep{peng2018} produce policies robust to simulator miscalibration; real-to-sim refinement \citep{chebotar2019} narrows the gap in the other direction; offline RL \citep{levine2020,kumar2020} bypasses simulation entirely by learning from logged real-world interaction. Whilst each of these processes are documented in literature, neither serves as the default for spatial applications.

Three features make sim-to-real transfer particularly challenging for GIScience. Spatial simulators are rarely built for RL; they serve analysis, visualisation, or scenario studies, and their interfaces, fidelity, and computational cost are poorly matched to the millions of interactions RL typically requires. Real-world spatial data are often proprietary or sensitive, which makes the offline RL alternative harder than in domains with large open datasets. And the reality being approximated is itself non-stationary (climate shifts, urban growth, land-use change), so a policy that closes the sim-to-real gap for 2025 may reopen it in 2030. Reported in-simulation performance therefore overstates field reliability, and published demonstrations often fail to replicate in operational conditions. Closing the gap requires a discipline more than another method: every spatial RL paper with deployment aspirations should include a reproducible sim-to-real protocol, reviewers should ask for one, and deployments should be instrumented to detect the drift that will eventually make yesterday's policy obsolete.

\subsection{Gaps as a system, not as a list}\label{sec:5.7}

It is tempting to treat the gaps as independent engineering problems, each with its own literature and solution (Table~\ref{tab:4}). They are not independent. State representation conditions reward specification (dense rewards on coarse representations become implicit shaping); reward specification conditions evaluation (shifted rewards reveal shifted behaviour); generalisation conditions safety (policies that fail to generalise fail to be safe); and sim-to-real transfer conditions all of the above. Problem D illustrates one such interaction: the state representation determined whether a policy transferred to unseen rows (Gaps 1 and 5), and only held-out evaluation revealed it (Gap 3). An agenda that addresses the gaps one at a time will produce incremental improvements in each but no integrated progress, so Section~\ref{sec:6} organises the agenda by deliverables, each addressing several gaps. The maturity column of Table~\ref{tab:4} indicates which gaps can close first and which require the longest institutional lead time (Supplementary Appendix C.1).

\begin{landscape}

\begingroup
\footnotesize
\setlength{\LTcapwidth}{\linewidth}
\setlength{\LTpre}{6pt}\setlength{\LTpost}{6pt}
\begin{longtable}{>{\raggedright\arraybackslash\hspace{0pt}}p{\dimexpr 0.1361\linewidth-2\tabcolsep-0.2pt\relax}>{\raggedright\arraybackslash\hspace{0pt}}p{\dimexpr 0.1776\linewidth-2\tabcolsep-0.2pt\relax}>{\raggedright\arraybackslash\hspace{0pt}}p{\dimexpr 0.1657\linewidth-2\tabcolsep-0.2pt\relax}>{\raggedright\arraybackslash\hspace{0pt}}p{\dimexpr 0.2130\linewidth-2\tabcolsep-0.2pt\relax}>{\raggedright\arraybackslash\hspace{0pt}}p{\dimexpr 0.3076\linewidth-2\tabcolsep-0.2pt\relax}}
\caption{The six methodological gaps: symptom in the current literature, consequence for practice, anchor references, and the level of maturity at which each gap bites most acutely.}\label{tab:4}\\
\toprule
\textbf{Gap} & \textbf{Symptom in the literature} & \textbf{Consequence for practice} & \textbf{Anchor references} & \textbf{Level of maturity at which the gap most acutely bites} \\
\midrule
\endfirsthead
\multicolumn{5}{l}{\textit{(continued)}}\\
\toprule
\textbf{Gap} & \textbf{Symptom in the literature} & \textbf{Consequence for practice} & \textbf{Anchor references} & \textbf{Level of maturity at which the gap most acutely bites} \\
\midrule
\endhead
\bottomrule
\endfoot
\textbf{1. Spatial state representation} & Ad hoc encoder choices; raster, graph, and hybrid encoders rarely compared head-to-head & Published results cannot be compared; generalisation compromised from the encoder onward & \citet{battaglia2018}; \citet{sanchezgonzalez2020}; \citet{wang2022b}; \citet{gu2023}; \citet{zhang2024} & (ii) Simulation-based evaluation. The conceptual apparatus (GNNs, CNNs, transformers) is mature; the gap is that comparable simulation benchmarks that isolate the encoder from the policy do not exist. Closing it requires shared benchmark suites, not new mathematics. \\ \addlinespace[2pt]
\textbf{2. Reward specification} & Rewards embedded in Methods without ablation; shaping rarely potential-based; multi-objective trade-offs implicit & Algorithm comparisons confounded by reward engineering; implicit value judgements uninspected & \citet{ng1999}; \citet{leike2017}; \citet{amodei2016}; \citet{chapman2023}; \citet{wu2024} & (i) and (iii) jointly. At level (i) the field lacks shared frameworks for eliciting and auditing stakeholder preferences that determine multi-objective weightings. At level (iii) deployment is blocked because the value judgements embedded in the reward have not been scrutinised by the institutional processes that would legitimise them. Level (ii) is comparatively well served: ablation is technically straightforward once the frameworks and audit trails at (i) and (iii) exist. \\ \addlinespace[2pt]
\textbf{3. Evaluation under geographic distribution shift} & Train and test on the same map; few held-out geography protocols across regions, seasons, or regimes & Optimistic literature; policies fail silently off home terrain; ecological tipping points missed & \citet{kiran2022}; \citet{taylor2009}; \citet{tobin2017}; \citet{lapeyrolerie2022}; \citet{meyer2019}; \citet{ploton2020} & (ii) Simulation-based evaluation. The conceptual apparatus (held-out sets, block cross-validation) is mature in spatial statistics and machine learning; the gap is that spatial RL simulators and reporting practices have not internalised it. The six-step protocol in Section~\ref{sec:6.1.1} is a level (ii) intervention. \\ \addlinespace[2pt]
\textbf{4. Safety-aware deployment} & Safety reported qualitatively; constraint estimators and shields rarely integrated; ecological-flow constraints rarely modelled & Operational deployment blocked by liability; no reference architectures to adapt & \citet{altman1999}; \citet{alshiekh2018}; \citet{ray2019}; \citet{shalevshwartz2016}; \citet{xu2021}; \citet{ficchi2016} & (iii) Deployment certification. The mathematical structures (constrained MDPs, shielding logic) at level (i) are mature and simulation-based safety evaluation at level (ii) is achievable with existing methods. What blocks operational adoption is the regulatory, monitoring, and rollback apparatus at level (iii), which exists in mature domains (autonomous vehicles, aviation) but not in most GIScience deployment contexts. \\ \addlinespace[2pt]
\textbf{5. Generalisation across geographies and embodiments} & Transfer and meta-RL rarely applied to spatial tasks; generalisation reported only when it works & Policies do not scale across regions, seasons, or agent bodies; retraining is the default & \citet{finn2017}; \citet{duan2016}; \citet{zhu2023}; \citet{tobin2017}; \citet{subramanian2018}; \citet{kirk2023} & (i) and (ii). At level (i) the theoretical framework for out-of-distribution generalisation in RL remains actively contested (see \citealp{kirk2023} survey). At level (ii) shared cross-geography benchmarks are only just emerging (\citealp{cobbe2019} in general RL; GEO-Bench, \citealp{lacoste2023}, in remote sensing) and none yet target spatial RL specifically. Level (iii) certification is a distant concern until (i) and (ii) close. \\ \addlinespace[2pt]
\textbf{6. Sim-to-real transfer} & Simulator-trained policies tested in-sim; real-to-sim loop rarely closed; ecological field-trial cost ignored & Reported performance overstates in-vivo reliability; deployments replicate poorly & \citet{peng2018}; \citet{chebotar2019}; \citet{levine2020}; \citet{kumar2020}; \citet{lapeyrolerie2022} & (iii) Deployment certification, with strong dependence on (ii). Domain randomisation and offline RL provide level (i) machinery; level (ii) evaluation on realistic simulators is expensive but feasible; the binding constraint is level (iii) because closing the sim-to-real loop requires an operational deployment programme with real-world monitoring, and few academic groups have institutional access to such programmes. \\
\end{longtable}
\endgroup

\end{landscape}

\subsection{Are the gaps spatially specific or spatially aggravated?}\label{sec:5.8}

Are the six gaps unique to spatial RL, or general RL concerns that become more visible in spatial settings? They split into two categories, and the distinction matters for how the GIScience community should invest its methodological attention.

Gap 1 (spatial state representation) and Gap 3 (evaluation under geographic distribution shift) are spatially specific in a strong sense. Gap 1 rests on the fact that geographic data mix modalities in ways non-spatial RL rarely encounters: rasters, vectors, graphs, and point clouds coexist in a single problem, and the choice of how to encode them has no direct analogue in Atari or MuJoCo benchmarks. Gap 3 rests on specifically spatial concepts: Tobler's first law of geography \citep{tobler1970}, spatial autocorrelation and its local structure \citep{anselin1995}, the modifiable areal unit problem \citep{openshaw1984}, and the interaction between aggregation scale and the reward surface. A generic RL review will not encounter these issues, and closing these two gaps requires the geographic judgement that defines GIScience.

Gaps 2 (reward specification), 4 (safety), 5 (generalisation), and 6 (sim-to-real transfer) are spatially aggravated rather than spatially specific. They exist in every application of RL; what distinguishes their spatial forms is intensity, not kind. Reward horizons are typically longer (seasonal, annual, decadal), safety envelopes are physical rather than digital, generalisation is demanded over geographies, seasons, or regimes rather than over instances, and simulators are GIScience or physics simulators with the fidelity issues those bring. For these four gaps the GIScience contribution is to import, adapt, and enforce discipline that exists in the broader RL literature, a less glamorous role than inventing methods but the one that closes the last mile between demonstration and deployment.

A second axis separates remedies. Every gap needs methodological remedies (evaluation protocols, reporting standards, benchmarks), and Gaps 3 to 6 also need infrastructure (open benchmarks, shared safety architectures, community held-out sets) that requires coordination beyond individual groups. This is why the medium-horizon deliverables of Section~\ref{sec:6.2} are heavier than the short-horizon deliverables of Section~\ref{sec:6.1}.

\section{A Research Agenda Matched to the Gaps}\label{sec:6}

We organise the agenda around deliverables with three horizons: short (achievable within two years and within a single research group), medium (five years, requiring community coordination), and long (a decade, requiring institutional investment). Table~\ref{tab:5} summarises the mapping between deliverables, gaps, horizons, and the existing literature each deliverable can build on; the remainder of this section develops each row.

\begingroup
\footnotesize
\setlength{\LTcapwidth}{\linewidth}
\setlength{\LTpre}{6pt}\setlength{\LTpost}{6pt}
\begin{longtable}{>{\raggedright\arraybackslash\hspace{0pt}}p{\dimexpr 0.2647\linewidth-2\tabcolsep-0.2pt\relax}>{\raggedright\arraybackslash\hspace{0pt}}p{\dimexpr 0.1591\linewidth-2\tabcolsep-0.2pt\relax}>{\raggedright\arraybackslash\hspace{0pt}}p{\dimexpr 0.0750\linewidth-2\tabcolsep-0.2pt\relax}>{\raggedright\arraybackslash\hspace{0pt}}p{\dimexpr 0.5012\linewidth-2\tabcolsep-0.2pt\relax}}
\caption{Research deliverables matched to methodological gaps and horizons, with literature that each deliverable can build on.}\label{tab:5}\\
\toprule
\textbf{Deliverable} & \textbf{Horizon} & \textbf{Gaps} & \textbf{Foundations to build on} \\
\midrule
\endfirsthead
\multicolumn{4}{l}{\textit{(continued)}}\\
\toprule
\textbf{Deliverable} & \textbf{Horizon} & \textbf{Gaps} & \textbf{Foundations to build on} \\
\midrule
\endhead
\bottomrule
\endfoot
Reproducible benchmark suite for spatial encoders & Short (1--2 yr) & 1, 3 & \citet{battaglia2018}; \citet{sanchezgonzalez2020}; \citet{mnih2015}; \citet{wang2022b}; \citet{gu2023}; \citet{zhang2024} \\ \addlinespace[2pt]
Reward-ablation reporting standard & Short (1--2 yr) & 2 & \citet{ng1999}; \citet{amodei2016}; \citet{leike2017}; \citet{ferrermestres2021}; \citet{wu2024} \\ \addlinespace[2pt]
Held-out-geography evaluation protocol & Short (1--2 yr) & 3, 5 & \citet{kiran2022}; \citet{taylor2009}; \citet{tobin2017}; \citet{lapeyrolerie2022}; \citet{chapman2023} \\ \addlinespace[2pt]
Reference safety architecture for spatial RL & Medium (3--5 yr) & 4 & \citet{altman1999}; \citet{alshiekh2018}; \citet{ray2019}; \citet{shalevshwartz2016}; \citet{xu2021} \\ \addlinespace[2pt]
Open benchmark of geographic distribution shift & Medium (3--5 yr) & 3, 5 & \citet{kiran2022}; \citet{tobin2017}; \citet{duan2016}; \citet{finn2017}; \citet{yousefi2026}; \citet{phankamolsil2025} \\ \addlinespace[2pt]
Integrated sim-to-real deployment pipeline & Medium (3--5 yr) & 6 & \citet{peng2018}; \citet{chebotar2019}; \citet{levine2020}; \citet{kumar2020}; \citet{subramanian2018}; \citet{altamimi2022} \\ \addlinespace[2pt]
Domain-randomised foundation models for spatial tasks & Long (5--10 yr) & 1, 5, 6 & \citet{jumper2021}; \citet{tobin2017}; \citet{hafner2020}; \citet{schrittwieser2020}; \citet{karras2023} \\ \addlinespace[2pt]
Interdisciplinary training for spatial AI researchers & Long (5--10 yr) & all & \citet{longley2015}; \citet{church2009}; \citet{sutton2018}; \citet{arulkumaran2017}; \citet{lapeyrolerie2022}; \citet{chapman2023}; \citet{zhang2024} \\
\end{longtable}
\endgroup

\subsection{Short-horizon deliverables}\label{sec:6.1}

Three deliverables are within reach of individual research groups and would compound in impact. A reproducible benchmark suite for spatial state encoders would pair standardised input geographies (rasters, graphs, point clouds) with reference tasks, against which new encoders can be evaluated independently of the policy architecture. A reward ablation reporting standard would require every spatial RL paper to report, as a supplementary table, the performance of the proposed method under ablated rewards (sparse only, shaped, multi-objective), so that readers can separate algorithmic contribution from reward engineering. A held-out geography evaluation protocol would fix a small set of conventions (how to split maps, how to report the gap between in-distribution and out-of-distribution performance, how to document the geographic structure of the split) that authors could adopt immediately and editors could require. None of these requires new algorithms; all would improve the evidence base within two years of adoption.

\subsubsection{A minimum viable held-out geography protocol}\label{sec:6.1.1}

Held-out geography evaluation would remain aspirational without a procedure that a research group can adopt now. We propose a six-step protocol that requires no community-wide agreement to enact.

\begin{itemize}

\item Step 1. Declare the intended geographic distribution to which the trained policy should generalise. This is the analogue of the deployment distribution in supervised learning, and it must be described in words before any split is performed. Examples include All Australian temperate coastal watersheds; All European mid-density urban intersections; All boreal forest fire regimes with April to September fire seasons.

\item Step 2. Construct at least three types of held-out set from that declared distribution: (a) a random spatial hold-out that partitions available maps by simple random assignment; (b) a geographically clustered hold-out that assigns whole regions or watersheds to the test set to break spatial autocorrelation; and (c) a temporal hold-out that trains on one time window and tests on a strictly later one. We recommend (b) and (c) as primary because (a) understates true generalisation in the presence of spatial autocorrelation \citep{meyer2019,ploton2020}.

\item Step 3. Fit and tune only on the training portion, with any hyperparameter selection performed via cross validation inside the training portion. This step is standard in supervised learning but is not universally practised in RL where a common test map is often used for hyperparameter tuning.

\item Step 4. Report the primary metric on the training portion (in-distribution performance), on each held-out portion (out-of-distribution performance), and the gap between them. A method that scores 0.9 in-distribution and 0.4 out-of-distribution is not the same product as one that scores 0.75 in-distribution and 0.72 out-of-distribution, and both must be reported.

\item Step 5. Report seed variability using at least 30 random seeds and the median with bootstrap confidence intervals, following the reporting standard advocated by \citet{agarwal2021}. Point estimates from a single seed are not acceptable when policy variance across seeds is large.

\item Step 6. Publish the geographic split alongside the code, so that future work can compare on the same held-out sets. A simple JSON or Parquet file listing the identifier of each map, region, or time slice and its assigned partition suffices.

\end{itemize}

Problem D (Section~\ref{sec:4.4}) illustrates Steps 1, 3, 4, and 6 and, in part, Steps 2 and 5. The declared distribution is a single obstacle patrolling any row from 1 to 6 (Step 1); rows 2 to 4, or row 4 alone, form the training portion and rows 1, 5, and 6 are held out, a single geographic hold-out rather than the three types of Step 2, with a two-obstacle configuration as a compositional test; hyperparameters were fixed in advance (Step 3). Every condition scored 100\% on its training rows, whereas mean held-out success over 30 seeds was 0 for the row-aware policies and 0.67 to 0.80 for the row-blind policies (Step 4; Section~\ref{sec:4.4} gives bootstrap intervals for these means rather than the medians of Step 5), and the split is published with the code (Step 6). Reporting only the in-distribution figure would have hidden the entire difference between the representations.

\subsection{Medium-horizon deliverables}\label{sec:6.2}

Three further deliverables require community coordination. A reference safety architecture for spatial RL, an open-source implementation of the three-layer pattern (policy, constraint estimator, shield) with documented extension points, would lower the cost of safe deployment. An open benchmark of geographic distribution shift, analogous to nuScenes or Waymo Open but for spatial resource allocation and monitoring tasks, would create the evaluation substrate that GIScience currently lacks. An integrated sim-to-real deployment pipeline, published as a tutorial with reproducible code, would turn sim-to-real transfer from an art into a craft. Each is five-year rather than two-year work because it requires several groups to agree on standards, software interfaces, and evaluation conventions. Funding bodies that wish to accelerate spatial RL should prioritise coordination mechanisms as much as algorithmic novelty.

\subsection{Long-horizon deliverables}\label{sec:6.3}

Two deliverables require institutional investment on a decadal timescale. Domain-randomised foundation models for spatial tasks, large pre-trained policy or world-model networks that can be fine-tuned for specific applications, would address Gaps 1, 5, and 6 together; the analogy is AlphaFold \citep{jumper2021}, whose outputs became a starting point for many downstream tasks in structural biology. The second is interdisciplinary training. Spatial RL sits at the intersection of machine learning, operations research, and GIScience, yet few graduate programmes train researchers across all three. Targeted curricula, summer schools, and joint research centres are the institutional infrastructure that will determine whether the field coheres or continues to fragment.

\subsection{The practical-utility lens}\label{sec:6.4}

For each deliverable, the practical-utility case should be made explicit. A benchmark suite accelerates practice by letting operators know which encoder survives contact with their data. A safety architecture accelerates deployment by letting agencies adopt RL under their existing liability regime. Held-out geography evaluation tells decision makers whether a trained policy will work outside the training region. Distribution-shift benchmarks accelerate procurement by defining the evidence vendors must supply. Foundation models lower the cost of each new application. Interdisciplinary training supports everything else, by ensuring that researchers understand both the methods and the contexts in which they will be used, and can draw on lessons from other fields.

The agenda is thus a plan for making RL a reliable instrument of practical spatial decision support, not a pure research agenda, and the distinction matters for how funding bodies evaluate proposals. An agenda judged purely on algorithmic novelty will underinvest in benchmarks, safety architectures, and interdisciplinary training, the deliverables that most directly enable practical impact, because these are hard to frame as novel in the narrow algorithmic sense. An agenda framed around closing the gaps that constrain deployment reverses that incentive. For GIScience, whose traditions already privilege applied rigour, this reframing aligns the field's values with the methods it increasingly uses.

\subsection{The review corpus at a glance}\label{sec:6.5}

\begin{figure}
\centering
\includegraphics[width=0.73\linewidth]{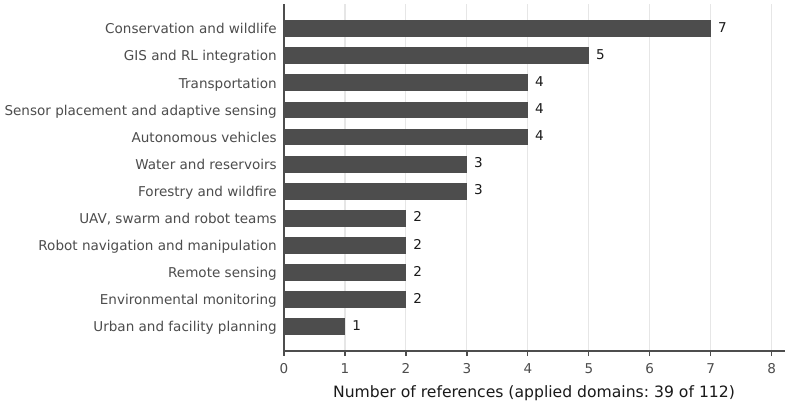}
\caption{Composition of the reference list (112 works). Bars count the 39 applied domain references by primary substantive application; each reference is assigned to exactly one domain. The other 73 references are foundational or methodological. The classification is reproducible from the coding sheet in the repository.}\label{fig:7}
\end{figure}

Figure~\ref{fig:7} summarises the 112 works cited in this review. Applied domain references (39 of 112) span robot navigation and manipulation, autonomous vehicles, UAV and robot teams \citep{wang2022a,wang2026}, sensor placement and adaptive sensing \citep{krause2008,flaspohler2019}, environmental and air quality monitoring \citep{chang2020,karmoude2025}, conservation and wildlife protection \citep{yang2014,fang2015,xu2021,ferrermestres2021,lapeyrolerie2022}, forestry and wildfire management \citep{subramanian2018,altamimi2022,murray2025}, water and reservoir operations \citep{phankamolsil2025,wu2024}, urban and facility planning \citep{church2009}, transportation \citep{chu2020,xu2023}, remote sensing \citep{liu2024}, and GIS and RL integration \citep{gu2023,karras2023,yousefi2026,zhang2024}. The remaining 73 references (65\%) are foundational or methodological, covering RL algorithms, theory, evaluation, safety, transfer and meta-learning, spatial statistics, and syntheses of RL in ecology \citep{chapman2023}.

The 35 to 65 percent split between applied and foundational references describes our corpus, not the structure of the underlying literature. Our reading suggests that spatial RL applications appear across a wide range of journals that seldom cite one another, but we did not perform co-citation, bibliographic coupling, or other bibliometric analysis, so this dispersion is a hypothesis for future bibliometric work rather than a finding of this review.

\section{Practical Utility: From Research Agenda to Deployment}\label{sec:7}

The purpose of the agenda is to improve practice, and practitioners making decisions today cannot wait a decade. This section translates the agenda into immediate design choices through a decision flowchart, an implementation checklist, and a set of commissioning expectations for decision makers.

\subsection{A decision flowchart}\label{sec:7.1}

\begin{figure}
\centering
\includegraphics[width=1\linewidth]{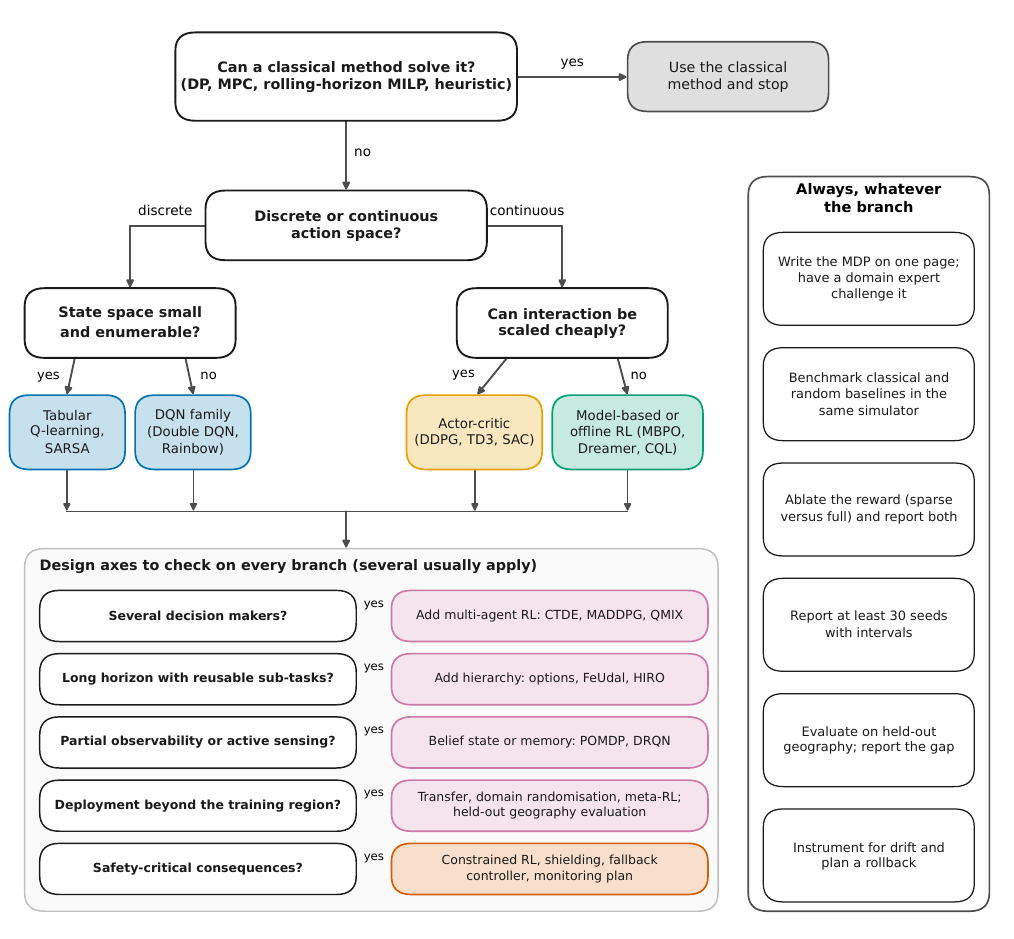}
\caption{A practitioner's flowchart for spatial RL. Boxes with bold text are decision questions. Shaded boxes recommend method classes, coloured as in Figure~\ref{fig:2}: dark blue value-based, orange actor-critic, green model-based or offline, purple augmentations, vermilion safety layers, grey the classical route. The lower panel lists design axes to check on every branch, and the right panel practices that apply to every project.}\label{fig:8}
\end{figure}

Figure~\ref{fig:8} organises spatial decision problems along design axes that most projects benefit from confronting explicitly, as a non-exclusive checklist rather than a decision tree yielding a single algorithm. The first question is whether a classical method (dynamic programming, model predictive control, mixed integer programming with a rolling horizon, or a well-designed heuristic) can solve the problem. If so, use it and stop; RL's amortised policy learning is worth the deployment overhead only when the environment model is unknown, when interaction can be scaled, or when adaptation must proceed faster than replanning permits. The base method class then follows from action space cardinality, state space tractability, and the cost of interaction. Agent count, horizon length, observability, generalisation demand, and safety criticality are overlays to check on every branch rather than end-of-tree conditions, and a set of practices applies whatever the branch.

\begingroup
\footnotesize
\setlength{\LTcapwidth}{\linewidth}
\setlength{\LTpre}{6pt}\setlength{\LTpost}{6pt}
\begin{longtable}{>{\raggedright\arraybackslash\hspace{0pt}}p{\dimexpr 0.2462\linewidth-2\tabcolsep-0.2pt\relax}>{\raggedright\arraybackslash\hspace{0pt}}p{\dimexpr 0.2077\linewidth-2\tabcolsep-0.2pt\relax}>{\raggedright\arraybackslash\hspace{0pt}}p{\dimexpr 0.2231\linewidth-2\tabcolsep-0.2pt\relax}>{\raggedright\arraybackslash\hspace{0pt}}p{\dimexpr 0.3231\linewidth-2\tabcolsep-0.2pt\relax}}
\caption{Practical deployment guidance for each major flowchart branch: problem signature, recommended method class, top methodological risks, and implementation references.}\label{tab:6}\\
\toprule
\textbf{Problem signature} & \textbf{Recommended method class} & \textbf{Top risks to anticipate} & \textbf{Implementation references} \\
\midrule
\endfirsthead
\multicolumn{4}{l}{\textit{(continued)}}\\
\toprule
\textbf{Problem signature} & \textbf{Recommended method class} & \textbf{Top risks to anticipate} & \textbf{Implementation references} \\
\midrule
\endhead
\bottomrule
\endfoot
Discrete action space, small state space (grids, small graphs) & Tabular Q-learning or SARSA & Scalability wall at large grids; reward shaping sensitivity & \citet{watkins1992}; \citet{rummery1994}; \citet{sutton2018} \\ \addlinespace[2pt]
Discrete action space, large state space (raster maps, transport networks, landscape stands) & DQN family (Double DQN, Rainbow) & Deadly triad instability; overestimation bias; long training & \citet{mnih2015}; \citet{vanhasselt2016}; \citet{hessel2018}; \citet{altamimi2022}; \citet{yousefi2026} \\ \addlinespace[2pt]
Continuous action space, abundant data (driving, UAV control) & DDPG, TD3, SAC (model-free continuous control) & Sample complexity; sim-to-real gap; reward weighting & \citet{lillicrap2016}; \citet{fujimoto2018}; \citet{haarnoja2018}; \citet{phankamolsil2025} \\ \addlinespace[2pt]
Continuous action, limited data (agriculture, environmental control, conservation) & Model-based RL (Dreamer, MBPO) or offline RL & Model error compounding; offline distribution shift; model-fit diagnostics rare & \citet{hafner2020}; \citet{janner2019}; \citet{levine2020}; \citet{kumar2020}; \citet{lapeyrolerie2022}; \citet{chapman2023} \\ \addlinespace[2pt]
Multiple cooperating/competing agents (fleets, swarms, ranger patrols) & MARL: MADDPG, QMIX, CTDE patterns & Non-stationarity; scaling beyond \textasciitilde{}50 agents; coordination evaluation & \citet{lowe2017}; \citet{foerster2018}; \citet{rashid2020}; \citet{tampuu2017}; \citet{yang2014}; \citet{fang2015} \\ \addlinespace[2pt]
Long horizon with reusable sub-tasks (forest management, multi-season planning) & Hierarchical RL: options, FeUdal, HIRO & Sub-goal discovery fragility; termination design & \citet{sutton1999}; \citet{vezhnevets2017}; \citet{nachum2018}; \citet{subramanian2018} \\ \addlinespace[2pt]
Partial observability or active sensing (environmental monitoring, conservation surveys) & POMDPs; DRQN; belief-state / memory-augmented policies & Memory capacity; belief-update cost; observation noise modelling & \citet{hausknecht2015}; \citet{parisotto2020}; \citet{krause2008}; \citet{ferrermestres2021} \\ \addlinespace[2pt]
Deployment across regions, seasons, embodiments & Transfer learning, domain randomisation, meta-RL (MAML) & Meta-objective specification; randomisation-vs-specialisation trade-off & \citet{tobin2017}; \citet{finn2017}; \citet{taylor2009}; \citet{zhu2023}; \citet{karras2023} \\ \addlinespace[2pt]
Safety-critical deployment (AVs, sprayers, drones, ecological flow constraints) & Constrained RL (CMDP), shielding, risk-sensitive policies & Constraint estimator accuracy; shield composability; tail-event reporting & \citet{altman1999}; \citet{alshiekh2018}; \citet{ray2019}; \citet{shalevshwartz2016}; \citet{xu2021} \\
\end{longtable}
\endgroup

The checklist is a simplification. Most realistic deployments occupy more than one branch: a warehouse fleet is discrete, multi-agent, long-horizon, and safety-critical, and therefore combines DQN-family methods with multi-agent RL, hierarchical decomposition, and a constrained or shielded outer layer. The value of the flowchart and of Table~\ref{tab:6} is not to produce a single answer but to ensure that no major decision axis is overlooked: practitioners who traverse the flowchart at the start of a project confront the full architecture of their problem, and the table then indicates which risks to budget for and which literature to consult.

\subsection{An implementation checklist}\label{sec:7.2}

Seven concrete steps translate the research agenda into immediate practice:

\begin{itemize}

\item Write the MDP down before writing any code. States, actions, transitions, reward, discount, and horizon fit on one page, which a domain expert should review before any simulator is built. This step alone prevents many reward specification and state representation failures.

\item Build the minimum viable environment. A simulator that is small enough to debug, large enough to expose the sequential structure, and instrumented from day one with learning-curve plots, value-function visualisations, and rollout videos.

\item Benchmark classical baselines. Greedy, MILP, rule-based, and random policies should be evaluated in the same simulator before any RL method is introduced. RL that fails to beat these baselines is not ready for deployment regardless of how novel the algorithm is.

\item Select an algorithm from Figure~\ref{fig:8} and use a mature implementation. Stable-Baselines3, RLlib, CleanRL, and equivalents are standardised and well tested. Custom implementations should be deferred until a reference implementation has been shown to learn, and implementation details such as tie-breaking and termination rules should be reported, because in Problem A such a detail decided whether a reward appeared to work.

\item Ablate the reward. Training the selected algorithm under both the full reward and a sparse goal-only reward, and reporting both, quantifies the contribution of reward engineering and makes comparisons honest.

\item Evaluate on held-out geography. Training and evaluation on the same map is not evaluation. At minimum, a second map, a second season, or a second set of perturbations should be run and the in-distribution/out-of-distribution gap reported.

\item Deploy with a safety layer. No first-generation learned policy should act in a safety-critical setting without a rule-based or model-predictive fallback that can override it when predicted risk exceeds threshold.

\end{itemize}

\subsection{Commissioning expectations for decision makers}\label{sec:7.3}

The commissioning of RL-based spatial systems in areas such as transportation, agricultural services, environmental agencies, defence organisations, or urban planning bureaus should expect three deliverables from any technical team claiming RL-based capability: a written problem formalisation (the MDP) that a domain specialist can read and challenge; an evaluation protocol that includes classical baselines, reward ablations, and held-out geography tests, with results reported whether or not they favour the method; and a safety and monitoring plan that explains what the deployed system does when its confidence is low or when observed conditions fall outside the training distribution. The absence of any of these signals that the project is not yet ready for deployment, however compelling the demonstrations.

Equally important is the governance of failure. Failures of classical optimisation are typically attributable to data errors or infeasibility and are easily diagnosed. RL failures are subtler (a policy that exploits a simulator quirk, a reward that incentivises undesired behaviour, a distributional shift between training and deployment), and diagnosing them requires logs, state visualisations, and counterfactual rollouts. Commissioning agencies should require these debugging tools as contractual deliverables; without them, post-incident review is impossible and the deployed system cannot be improved.

An honest research agenda must name the problems for which RL is not the answer. Three categories stand out. First, one-shot problems with known inputs: integer programming outperforms RL on classical facility-location instances, and the overhead of training a policy is not justified when the decision is made once. Second, problems where reliability outweighs optimality: in life-safety applications with established heuristics, the marginal gain from RL is rarely worth the deployment risk. Third, problems with insufficient simulation fidelity or insufficient data: RL needs interaction, and fabricated interaction produces fabricated policies. Practitioners should recognise these cases and redirect effort toward the methods that fit. This redirection is itself a form of practical utility: it protects public resources from being spent on deployments that were never going to work.

\section{Conclusion}\label{sec:8}

Reinforcement learning is a mature instrument for sequential decision making, and its spatial applications are growing rapidly. In our reading of the literature, methodological discipline in state representation, reward specification, evaluation, safety, generalisation, and sim-to-real transfer has not kept pace with algorithmic development. This review has unified disparate spatial RL problems under a common MDP framework, illustrated with four small simulations how state, reward, and evaluation choices can change whether a policy works and whether its failures are visible, named six methodological gaps, and translated them into a research agenda with short, medium, and long-horizon deliverables. The agenda addresses methodologists, because closing the gaps requires methodological work, and practitioners and decision makers, because practical utility is what justifies that work.

We argue that progress in spatial RL over the next decade will depend as much on new algorithms as on the disciplined execution of unglamorous deliverables: benchmarks, evaluation protocols, safety architectures, and interdisciplinary training. For GIScience the opportunity is distinctive. The community has deep expertise in geographic data, geographic variability, and the institutional contexts in which spatial decisions are made, and that expertise is what the agenda requires. A held-out geography protocol is fundamentally a GIScience contribution: it requires judgement about what counts as a meaningful geographic split, how to represent spatial autocorrelation in the splitting, and how to relate the split to the downstream decision. The same holds for the encoder benchmark, the safety architecture, and the distribution-shift benchmark, each of which combines machine learning fluency with geographic judgement.

If GIScience leads the closure of these gaps, spatial RL can become a mature instrument of spatial decision support that decision makers can trust, operators can deploy, and researchers can improve in measurable, cumulative steps. The agenda we propose is deliberately concrete and matched to the strengths of the GIScience community, and a journal of record in geographic information science is well placed to help convene and adjudicate it.

\section*{Data and codes availability statement}

All code, simulation configurations, raw results, the results manifest from which every reported number is generated, statistical analyses, figure scripts, and the reference coding sheet are openly available at \url{https://github.com/EAfrifa-Yamoah/rl-spatial-decision-making} (release v6.0.0) and archived on Zenodo \url{https://doi.org/10.5281/zenodo.23529868} under the MIT License.

\section*{Use of generative AI}

The authors used Claude Opus 5.5 (Anthropic) to help support the writing of the Python simulation code for the four canonical problems and the editing of the text. All code was executed in Python, and every reported number can be reproduced from the archived code. The authors take full responsibility for the content.

\end{document}